%% file: ikm_opt.tex
\RequirePackage{fix-cm}
\documentclass[11pt]{article}

\usepackage{fullpage}
\usepackage[round]{natbib}

\usepackage[utf8]{inputenc}
\usepackage{amsmath,amssymb,amsthm,mathtools}
\usepackage{booktabs}
\usepackage{array}
\usepackage{tabularx}
\usepackage{multirow}
\usepackage{float}
\usepackage{graphicx}
\usepackage{enumitem}
\usepackage{arydshln}
\usepackage{xcolor}
\usepackage{soul}
\usepackage{url}
\usepackage{setspace}
\usepackage{algorithm}
\usepackage{algpseudocode}
\usepackage[textsize=scriptsize,textwidth=2cm]{todonotes}

\definecolor{navy}{rgb}{0.0,0.0,0.5}
\usepackage{hyperref}
\hypersetup{
    colorlinks=true,
    linkcolor=blue,
    citecolor=navy,
    filecolor=magenta,
    urlcolor=cyan,
}

\definecolor{DarkGreen}{rgb}{0.1,0.5,0.1}
\definecolor{DarkRed}{rgb}{0.5,0.1,0.1}
\definecolor{DarkBlue}{rgb}{0.1,0.1,0.5}
\definecolor{DarkYellow}{rgb}{.79,.79,0}
\definecolor{unitednationsblue}{rgb}{0.36,0.57,0.9}
\definecolor{blue_ppt}{rgb}{0,0.6,0.93}
\definecolor{darkblue_ppt}{rgb}{0.05,0.4,0.8}
\definecolor{orange_ppt}{rgb}{0.82,0.5,0}
\definecolor{violet}{RGB}{138,43,226}

\newcommand{\Id}{\operatorname{Id}}

\newcommand{\tlhs}[1]{\hphantom{m_{t+1}}\mathllap{#1}}

\newcommand{\cosinetablerows}[1]{\csname @@input\endcsname{#1}}
\input{math_commands}
\input{defs}

\title{Optimizers through the Lens of Fixed-Point Iterations}

\author{{Tao Jiang\footnote{\,Fundamental AI Research (FAIR), Meta Superintelligence Labs
(\texttt{\{taojiang,dkal,linx\}@meta.com}).}
\qquad Tong Yang\footnote{\,Department of Electrical and Computer Engineering, Carnegie Mellon University (\texttt{tongyang@andrew.cmu.edu}).} \qquad Yuejie Chi\footnote{\,Department of Statistics and Data Science, Yale University (\texttt{yuejie.chi@yale.edu}).} \qquad Ashok Cutkosky\footnote{\,Mirendil \& Boston University (work on this paper was done while employed at Meta) (\texttt{ashok@cutkosky.com})}} \\[1ex]
{Dominik Kallusky$^*$
\qquad Aaron Defazio\footnote{\,OpenAI (work on this paper was done while employed at Meta) (\texttt{aaron.defazio@gmail.com}).} \qquad Lin Xiao$^*$}
\vspace{2ex}
}
\date{December 17, 2026}

\begin{document}
\maketitle

\begin{abstract}
The variety of momentum used in deep learning optimizers requires a general framework to understand their effectiveness and develop more powerful schemes.
We present a framework of fixed-point iterations---specifically, the inertial Krasnosel'ski\u{\i}--Mann (iKM) iteration---and show that it subsumes many forms of momentum as special cases, including their combinations with different inner optimizers in both single- and double-loop algorithms. In addition, we derive a momentum-of-momentum (M2) optimizer based on the general iKM iteration.
We conduct extensive experiments on training large language models and show that the M2 optimizer consistently outperforms specialized momentum methods.
We also investigate iteration-dependent hyperparameter scheduling for the M2 optimizer by adapting a near-optimal iKM parameter schedule. The adapted schedule further improves upon the best-tuned constant parameters.
\end{abstract}

\section{Introduction}
\label{sec:intro}

Momentum plays a critical role in accelerating first-order optimization methods \citep{polyak1964some, nesterov1983method} and has become an essential ingredient of modern deep learning optimizers \citep[e.g.,][]{Sutskever2013momentum, kingma2015adam, ma2019qhm, defazio2024road, defazio2025gpa}.
Consider the problem of minimizing $\E_\xi[f(x,\xi)]$ over $x\in\R^n$ and let $g_t:=\nabla f(x_t,\xi_t)$ be the stochastic gradient at~$x_t$ evaluated on some randomly sampled data~$\xi_t$.
Momentum is commonly formed as the exponential moving average of~$g_t$ (the dual sequence), or through combination of different primal sequences \citep[e.g.,][]{Tao2020primal,defazio2022momentum}.
See the first two columns of Table~\ref{tab:mom-as-ikm} for several optimizers with different forms of momentum.

Beyond the basic forms listed in Table~\ref{tab:mom-as-ikm}, momentum can also be formed with search directions other than the stochastic gradient~$g_t$.
For example, LaProp \citep{liu2020laprop} applies the heavy-ball momentum to the search direction of RMSProp \citep{rmsprop2012lecture}. As another example, the distributed training algorithm DiLoCo~\citep{douillard2024diloco} applies the Nesterov momentum to the aggregated update directions of multiple workers that employ their own local optimizers.
The analysis and design of these general momentum mechanisms require a more versatile framework than the classical gradient descent.

\begin{table}[t]
\label{tab:mom-as-ikm}
\centering
\def\namewidth{4.2cm}
{%
\begin{tabular}{@{}m{\namewidth}ll@{}}
\toprule
\textbf{Form of momentum} & \quad\textbf{Algorithm} &
\textbf{iKM parametrization in~\eqref{eqn:general-ikm-intro}} \\
& & {\small with $\alpha_t=\alpha$ and $T_t(x_t)=x_t - \alpha g_t$} \\
\midrule[0.8pt]
\parbox{\namewidth}{Heavy-ball momentum\\
(variant of \cite{polyak1964some})\!\!}
& $
\begin{aligned}
    \tlhs{m_t} &= \beta m_{t-1} + (1-\beta) g_t\\
    \tlhs{x_{t+1}} &= x_t - \alpha_t m_t
\end{aligned}
$
& $\lambda=1-\beta$, ~~$\mu=1$, ~~$\nu=0$ \\
\midrule
\parbox{\namewidth}{Nesterov momentum\\(a variant due to\\ \cite{Sutskever2013momentum})}
& $
\begin{aligned}
    \tlhs{m_t} &= \beta m_{t-1} + (1-\beta)g_t\\
    \tlhs{x_{t+1}} &= x_t - \alpha_t (\beta m_t + (1-\beta) g_t)
\end{aligned}
$
& $\lambda=1-\beta$, ~~$\mu=\beta$, ~~$\nu=\beta$ \\
\midrule
\parbox{\namewidth}{Quasi-Hyperbolic\\momentum (QHM)\\ \citep{ma2019qhm}}
& $
\begin{aligned}
    \tlhs{m_t} &= \beta m_{t-1} + (1-\beta) g_t\\
    \tlhs{x_{t+1}} &= x_t - \alpha_t \bigl(\gamma m_t + (1-\gamma)g_t\bigr)
\end{aligned}
$
&
$\lambda= 1-\beta$, ~~$\mu=\gamma$, ~~$\nu=\frac{\beta(1-\gamma)}{1-\beta}$ \\
\midrule
\parbox{\namewidth}{Generalized Primal\\ Averaging (GPA)\\ \citep{defazio2025gpa}} &
$
\begin{aligned}
\tlhs{x_t} &= \gamma z_t+(1-\gamma)w_t\\
\tlhs{w_{t+1}} &= w_t-\alpha_t g_t\\
\tlhs{z_{t+1}} &= \beta z_t+(1-\beta)w_{t+1}
\end{aligned}
$
&
$\lambda= 1-\beta$, ~~$\mu=\gamma$, ~~$\nu=\frac{\beta(1-\gamma)}{1-\beta}$ \\
\midrule
\parbox{\namewidth}{EMA-Nesterov\\ \citep{yau2026emanesterov}} &
$
\begin{aligned}
\tlhs{x_t} &= w_t+\kappa\, m_t \\
\tlhs{w_{t+1}} &= x_t-\alpha_t g_t\\
\tlhs{m_{t+1}} &= \beta m_t+(1-\beta)(w_{t+1}-w_t)
\end{aligned}
$
&
$\lambda= 1-\beta$, ~~$\mu=0$, ~~$\nu=\kappa+\frac{\beta}{1-\beta}$ \\
\bottomrule
\end{tabular}
}
\caption{%
Optimizers with various forms of momentum and their correspondence to the iKM iteration~\eqref{eqn:general-ikm-intro}. Under the constant parametrization in the third column and proper initialization, the iKM iteration generates the same sequence $\{x_t\}$ as the optimizers in the second column. Here~$g_t$ denotes a stochastic gradient at~$x_t$ and the momentum parameters satisfy $\beta\in[0,1)$ and $\gamma\in[0,1]$.
For EMA-Nesterov, the look-ahead parameter $\kappa$ is nonnegative. We focus on \emph{normalized} momentum, where the coefficients of $m_{t-1}$ and $g_t$ sum to~1.
Notice that QHM with $\gamma=1$ recovers the heavy-ball (Polyak) momentum, and with $\beta=\gamma$ yields Nesterov momentum.}
\end{table}

In this paper, we present a framework of \emph{fixed-point iterations} for modeling and developing momentum-based optimizers, where the source of momentum can encompass a variety of forms.
There is a large literature on fixed-point iterations \citep[e.g.,][and references therein]{berinde2007iterative,dong2022book,Saad2025acceleration}.
Specifically, we focus on the general inertial Krasnosel'ski\u{\i}--Mann (iKM) iteration \citep{dong2018general,cortild2025km}:
\begin{equation}\label{eqn:general-ikm-intro}
\begin{aligned}
y_t &= z_t + \mu_t(z_t - z_{t-1}), \\
x_t &= z_t + \nu_t(z_t - z_{t-1}), \\
z_{t+1} &= (1-\lambda_t) y_t + \lambda_t \, T_t(x_t),
\end{aligned}
\end{equation}
where $T_t:\R^n\to\R^n$ is an operator, and $\lambda_t\in(0,1]$, $\mu_t\in[0,1]$ and $\nu_t\geq 0$ are the inertial parameters.
Here the operators $T_t$ can be stochastic.
For example, with the definition
\begin{equation}\label{eqn:sgd-one-step}
T_t(x_t) =  x_t - \alpha_t \nabla f(x_t, \xi_t),
\end{equation}
the iteration $x_{t+1}=T_t(x_t)$ reduces to a single step of the stochastic gradient method, corresponding to $\nu_t=0$ and $\lambda_t=1$ (consequently $z_t=x_t$) in the iKM iteration~\eqref{eqn:general-ikm-intro}.

\bigskip

Our main results and contributions are summarized as follows.
\begin{itemize}
\item
We show that the various forms of momentum in Table~\ref{tab:mom-as-ikm} can be cast as special cases of the iKM iteration~\eqref{eqn:general-ikm-intro}. With a constant step size $\alpha_t=\alpha$ for all $t\geq 0$, the corresponding parameters $\mu_t$, $\nu_t$ and $\lambda_t$ are all constant and listed in the third column of Table~\ref{tab:mom-as-ikm}.
\item
The iKM framework accommodates much more general operators $T_t$ than the simple one-step update in~\eqref{eqn:sgd-one-step}.
Under mild assumptions on~$T_t$ (their expectations are non-expansive and have a common fixed point), optimizers in this framework automatically inherit existing convergence guarantees \cite[e.g.,][]{dong2022book,cortild2025km}.
\item
We derive a momentum-of-momentum (M2) optimizer from the general iKM iteration, and study its performance with iteration-dependent parameter schedules. In particular, we adapt the near-optimal iKM parameter schedule of \cite{yang2026stochastic} to the M2 optimizer and show that it can outperform the best-tuned constant parameters.
\item
We conduct extensive experiments on training large language models (LLMs) using optimizers in the iKM family. The general M2 optimizer
demonstrates consistent improvements: it lowers the average training loss, reduces sensitivity to the choice of inner optimizers and hyperparameters, and scales reliably across model sizes and training horizons.
\end{itemize}

The rest of this paper is organized as follows.
In Section~\ref{sec:fixed-point}, we provide background on fixed-point iterations, focusing on the general iKM iteration.
In Section~\ref{sec:opt-as-ikm}, we show that various momentum-based optimizers with iteration-dependent parameters $\alpha_t$, $\beta_t$ and $\gamma_t$ are special cases of the general iKM iteration.
In Section~\ref{sec:M2}, we derive a momentum-of-momentum (M2) optimizer and equip it with a near-optimal parameter schedule.
In Section~\ref{sec:experiments}, we present extensive numerical experiments comparing iKM-family optimizers paired with different inner optimizers.
We conclude the paper in Section~\ref{sec:conclusion} with additional remarks.

\section{Preliminaries on fixed-point iterations}
\label{sec:fixed-point}

Given an operator $T:\R^n\to\R^n$, the fixed-point problem is to find a point $x_*$ such that $T(x_*)=x_*$.
Suppose that $T$ is Lipschitz continuous, i.e., there exists $\rho\geq 0$ such that
\begin{equation}\label{eqn:Lipschitz}
\|T(x)-T(y)\| \leq \rho \|x-y\|, \qquad \forall \, x, y \in \R^n.
\end{equation}
If $\rho < 1$, meaning that the operator is \emph{contractive}, then the Banach fixed-point theorem \citep[e.g.,][Theorem~2.1]{berinde2007iterative} states that $T$ has a unique fixed point $x_*$ and the Picard iteration
\begin{equation}\label{eqn:Picard}
x_{t+1} = T(x_t) , \qquad t=0,1,2, \ldots,
\end{equation}
converges to $x_*$ from any starting point $x_0\in\R^n$.

Many iterative methods in optimization and equilibrium problems can be modeled as fixed-point iterations \citep[e.g.,][]{combettes2021strategies,dong2022book}.
For example, the gradient descent method $x_{t+1}=x_t - \alpha \nabla F(x_t)$, for minimizing a smooth function $F$, can be formulated as~\eqref{eqn:Picard} with $T = \Id - \alpha \nabla F$ (where $\Id$ denotes the identity map).
In this case, a fixed point of~$T$ corresponds to a stationary point of~$F$.
If $F$ is also strongly convex and the step size~$\alpha$ is sufficiently small, then~$T$ is contractive and~\eqref{eqn:Picard} converges to the unique minimizer of~$F$.

\subsection{KM iteration and its inertial variants}
\label{sec:ikm-basics}

The simple fixed-point iteration~\eqref{eqn:Picard} may fail to converge when the operator $T$ is merely nonexpansive, i.e., when $\rho=1$ in~\eqref{eqn:Lipschitz}. For example, applying~\eqref{eqn:Picard} to $T = -\Id$ from an initialization $x_0 \neq 0$ results in a sequence $x_{t+1}=-x_t$ that alternates between $x_0$ and $-x_0$ indefinitely.

A well-known method for constructing a convergent sequence from a nonexpansive operator~$T$ is the Krasnosel'ski\u{\i}--Mann (KM) iteration~\citep{mann1953mean,krasnoselskii1955two}:
\begin{equation}\label{eqn:km}
    x_{t+1} = (1-\lambda_t)x_t + \lambda_t T (x_t),
\end{equation}
where $\lambda_t\in(0,1]$ for all $t\geq 0$.
By anchoring the next step to the current iterate, the KM iteration dampens potential oscillations and allows the iterates to converge.
Let $\sigma_t=\sum_{\tau=0}^t \lambda_\tau(1-\lambda_\tau)$.
If $\sigma_t\to +\infty$, then $\{x_t\}$ converges to a fixed point of~$T$ \citep{reich1979weakconvergence} and the best known rate of convergence is $\|x_t-T(x_t)\|=o(1/\sqrt{\sigma_t})$ \citep{matsushita2017}.
For example, with constant parameter $\lambda_t=\lambda$ for all~$t$, the rate of convergence is $o(1/\sqrt{t})$.

Inspired by Polyak's heavy-ball inertia~\citep{polyak1964some} and Nesterov's acceleration method~\citep{nesterov1983method}, one can incorporate extrapolation along the difference of two consecutive iterates into the KM iteration to further enhance stability and achieve acceleration.
This yields the following three inertial variants of the KM iteration.

\begin{itemize}
\item The \textbf{Polyak KM iteration} \citep{alvarez2001inertial,dong2015accelerated}
replaces the first~$x_t$ in~\eqref{eqn:km} with an extrapolated sequence~$y_t$, with parameter $\mu_t\in[0,1]$:
\begin{equation}\label{eqn:det-hb-km}
\begin{aligned}
y_t &= x_t + \mu_t(x_t - x_{t-1}), \\
x_{t+1} &= (1-\lambda_t) y_t + \lambda_t T (x_t).
\end{aligned}
\end{equation}

\item The \textbf{Nesterov KM iteration}
\citep{moudafi2003convergence,mainge2008convergence}
feeds the operator~$T$ with an extrapolated sequence, i.e., $x_t$ is obtained by extrapolating an auxiliary sequence $z_t$:
\begin{equation}\label{eqn:det-nesterov-km}
\begin{aligned}
x_t &= z_t + \nu_t(z_t - z_{t-1}), \\
z_{t+1} &= (1-\lambda_t) x_t + \lambda_t T (x_t).
\end{aligned}
\end{equation}
Here the extrapolation parameter $\nu_t$ is nonnegative, but not restricted to the interval $[0,1]$.
\item The \textbf{Polyak--Nesterov KM iteration}
\citep{dong2018general, dong2021general}
is a generalization of the above two methods, where the two $x_t$'s in~\eqref{eqn:km} can be different extrapolations of the sequence~$z_t$:
\begin{equation}\label{eqn:det-hb-nes-km}
\begin{aligned}
y_t &= z_t + \mu_t(z_t - z_{t-1}), \\
x_t &= z_t + \nu_t(z_t - z_{t-1}), \\
z_{t+1} &= (1-\lambda_t) y_t + \lambda_t T (x_t).
\end{aligned}
\end{equation}
This method recovers~\eqref{eqn:det-hb-km} with $\nu_t=0$ (thus $z_t=x_t$) and recovers~\eqref{eqn:det-nesterov-km} with $\mu_t=\nu_t$ (thus $y_t=x_t$).
The special case of $\mu_t=0$ is often called the \emph{reflected} KM \citep[e.g.,][]{Moudafi2018}.
\end{itemize}

For a nonexpansive operator $T$, the Polyak--Nesterov KM iteration converges weakly to a fixed point of $T$ under suitably coupled parameter schedules, typically with $\lambda_t\in(0,1)$, $\mu_t\in[0,1)$, and $\nu_t\in[0,1]$ \citep{dong2018general}.
This guarantee extends to negative inertia settings, e.g., $\mu_t \in [0,1]$ with $\nu_t \leq 0$, or $\mu_t \in [-1,0]$ with $\nu_t \geq 0$, under additional restrictions on their schedules \citep{Dong2021ConvThmRates}.
In addition, if $\Id-T$ is also quasi-strongly monotone, then the convergence is strong and linear \citep{Dong2021ConvThmRates}.
Finally, accelerated variants like Fast KM have the last-iterate residual $\|x_t-T(x_t)\|$ converging at an $o(1/t)$ rate \citep{boct2023fast}.

\subsection{Stochastic iKM iteration}
\label{sec:stoch-ikm}
In practice, the exact operator $T$ is rarely accessible due to prohibitive computational cost and is often replaced with a stochastic realization at each step~$t$, modeled as
\begin{equation}\label{eqn:T-b-xi}
    T_t (\cdot) = T(\cdot) + b_t + \xi_t,
\end{equation}
where $T$ is nonexpansive, $b_t$ is a predictable bias (possibly depending on the history), and $\xi_t$ is a zero-mean random noise with bounded variance.
This stochastic oracle encapsulates updates using various stochastic gradient methods with single or multiple steps.

Based on the stochastic operator~$T_t$, it is straightforward to extend the KM iteration
\begin{equation}\label{eqn:stoch-km}
    x_{t+1} = (1-\lambda_t)x_t + \lambda_t T_t (x_t).
\end{equation}
In terms of the sample complexity, defined as the number of iterations~$K$ required to achieve $\E[\|x_K-T(x_K)\|]\leq\epsilon$, \citet{bravo2024stochastic} established an upper bound of $O(\epsilon^{-6})$ for the last-iterate residual, and \citet{cortild2026stochastic} obtained $O(\epsilon^{-4})$ for a randomly chosen iterate.
Both remain suboptimal relative to the theoretical lower bound of $\Omega(\epsilon^{-2})$, which holds for any algorithm calling the oracle $T_t$ once at each iteration \citep{foster2019complexity}.

Recently, \citet{yang2026stochastic} established a near-optimal sample complexity of $\widetilde{O}(\epsilon^{-2})$ for the general stochastic iKM iteration~\eqref{eqn:general-ikm-intro}, which we repeat here for ease of reference:
\begin{equation}\label{eqn:general-ikm}
\begin{aligned}
y_t &= z_t + \mu_t(z_t - z_{t-1}), \\
x_t &= z_t + \nu_t(z_t - z_{t-1}), \\
z_{t+1} &= (1-\lambda_t) y_t + \lambda_t T_t (x_t).
\end{aligned}
\end{equation}
Their sample complexity of $\widetilde{O}(\epsilon^{-2})$ matches the $\Omega(\epsilon^{-2})$ lower bound up to a logarithmic factor.
It is obtained under the following assumptions:
\begin{itemize}
\item The operator $T_t$ admits the decomposition~\eqref{eqn:T-b-xi}, where $T$ is nonexpansive, i.e., $\rho=1$ in~\eqref{eqn:Lipschitz}.
\item The accumulated root-mean-square bias, defined below, grows no faster than $\sqrt{K}$:
\begin{equation}\label{eqn:bias-growth}
B_K :=\textstyle \sum_{t=1}^{K-1}\sqrt{\E[\|b_t\|^2]} ~\leq O(\sqrt{K}).
\end{equation}
\item The random noise $\xi_t$ has zero mean and bounded variance, i.e., there exists $\sigma>0$ such that
\[
\E_t[\xi_t]=0 \quad\text{and}\quad \E_t[\|\xi_t\|^2]\leq\sigma^2 \quad\text{almost surely}, \quad\text{for all}~t\geq 0,
\]
where $\E_t[\cdot]$ denotes conditional expectation given the history of~\eqref{eqn:general-ikm} prior to querying~$T_t$.
\end{itemize}
Specifically, \citet{yang2026stochastic} constructed a joint schedule of the parameters $\{\lambda_t, \mu_t,\nu_t\}$ and showed that the residue error $\left(\E\left[\|v_K - T(v_K)\|^2\right]\right)^{1/2}$, for any $v_K\in\{x_K, y_K, z_K\}$, is on the order of
\begin{equation}\label{eqn:residue-error-rate}
O\left(\frac{1+1/a}{K}\inf_{x_*\in\Fix(T)}\|x_0-x_*\| + (1+a)\left(\frac{\sigma\log K}{\sqrt{K}} + \frac{B_K\log K}{K}\right)\right).
\end{equation}
Here $a>0$ is a hyperparameter that controls the construction of all three sequences (we will present the construction in Section~\ref{sec:M2-schedule}).
Under the assumption~\eqref{eqn:bias-growth} on $B_K$, this leads to an $\widetilde{O}(1/\sqrt{K})$ convergence rate, and the corresponding sample/iteration complexity is $\widetilde{O}(\epsilon^{-2})$.

\section{Optimizers as fixed-point iterations}
\label{sec:opt-as-ikm}

In this section, we map the momentum-based optimizers listed in Table~\ref{tab:mom-as-ikm}, as well as double-loop optimizers such as DiLoCo, into the stochastic iKM framework presented in Section~\ref{sec:stoch-ikm}.
We assume that the operator $T_t$ in~\eqref{eqn:general-ikm} can be modeled as running an inner optimizer, i.e.,
\begin{equation}\label{eqn:inner-opt}
T_t (x_t) = \texttt{InnerOptimizer} (x_t, N_t),
\end{equation}
where $N_t\geq 1$ is the number of inner optimization steps.
We denote the iterates generated by the inner optimizer as $\{\tilde{x}_{t,\tau}\}_{\tau=0}^{N_t}$.
For example, with classical SGD as the inner optimizer, we have
\[
\tilde{x}_{t,\tau+1} = \tilde{x}_{t,\tau} - \eta_{t,\tau} \nabla f(\tilde{x}_{t,\tau}, \xi_{t,\tau}),
\qquad \tau=0,\ldots,N_t-1.
\]
The inner optimizer is initialized with $\tilde{x}_{t,0}=x_t$ and returns  $T_t(x_t)=\tilde{x}_{t,N_t}$.
Notice that in general $T_t(x_t)$ is not the next iterate $x_{t+1}$, which is often obtained with additional steps involving forming auxiliary sequences and extrapolation, as done in the general iKM iteration~\eqref{eqn:general-ikm}.

Beyond SGD, the model in~\eqref{eqn:inner-opt} allows us to use a broad range of inner optimizers, including Adam \citep{kingma2015adam} and Muon \citep{jordan2024muon}.
We do not specify the step sizes $\{\eta_{t,\tau}\}_{\tau=0}^{N_t-1}$ or other inner optimizer hyperparameters explicitly in~\eqref{eqn:inner-opt}.
In practice, they can be chosen separately from the iKM parameters.
The basic assumption is that the inner optimizer itself is stable and convergent, not necessarily well tuned.

The algorithms listed in Table~\ref{tab:mom-as-ikm} are all single-loop optimizers, meaning that the corresponding operator~$T_t$ in the iKM iteration takes a single inner-optimizer step. In this case, we write
\begin{equation}\label{eqn:one-step-T}
T_t(x_t)=x_t - \eta_t d_t,
\end{equation}
where $\eta_t>0$ is a single step size and $d_t$ is a general search direction (such as~$g_t$ or the ones used in Adam and Muon) evaluated at~$x_t$.
In Sections~\ref{sec:heavy-ball}--\ref{sec:gpa}, we derive the equivalent parameters $\mu_t$, $\nu_t$ and~$\lambda_t$ in the iKM iteration~\eqref{eqn:general-ikm} in terms of the native parameters $\alpha_t$, $\beta_t$, and~$\gamma_t$ of the single-loop optimizers in Table~\ref{tab:mom-as-ikm}.
Here we allow $\beta_t$ and $\gamma_t$ to vary over iterations for full generality.
Then in Sections~\ref{sec:double-loop} and~\ref{sec:ema-nesterov}, we explain how double-loop optimizers DiLoCo \citep{douillard2024diloco} and EMA-Nesterov \citep{yau2026emanesterov} fit in the iKM framework.

\subsection{Heavy-ball momentum as Polyak KM iteration}
\label{sec:heavy-ball}

We start with the heavy-ball momentum with iteration-dependent parameter~$\beta_t$:
\begin{equation}\label{eqn:heavy-ball-normal}
\begin{aligned}
    m_t &= \beta_t m_{t-1} + (1-\beta_t)d_t,\\
    x_{t+1} &= x_t - \alpha_t m_t.
\end{aligned}
\end{equation}
By shifting the index of the second equation, we obtain
$m_{t-1} = -(x_t - x_{t-1}) / \alpha_{t-1}$. Then we have
\begin{align}
x_{t+1} &= x_t - \alpha_t\bigl(\beta_t m_{t-1} + (1-\beta_t) d_t\bigr) \nonumber \\
&=x_t- \alpha_t(1-\beta_t) d_t
 + \frac{\alpha_t\beta_t}{\alpha_{t-1}}(x_t-x_{t-1}).
\label{eqn:laprop-expanded}
\end{align}
On the other hand,
we can eliminate~$y_t$ from the Polyak KM iteration~\eqref{eqn:det-hb-km} and apply~\eqref{eqn:one-step-T} to obtain
\begin{equation}\label{eqn:polyak-km-rmsprop}
    x_{t+1}=x_t-\eta_t\lambda_t d_t +(1-\lambda_t)\mu_t(x_t-x_{t-1}).
\end{equation}
Comparing~\eqref{eqn:laprop-expanded} and~\eqref{eqn:polyak-km-rmsprop}, we establish their equivalence under the following relations:
\begin{equation}\label{eqn:laprop-polyak-map}
\eta_t = \alpha_t, \qquad
\lambda_t = 1-\beta_t, \qquad
\mu_t = \frac{\alpha_t}{\alpha_{t-1}}.
\end{equation}
If all parameters are constant, we have $\eta=\alpha$, $\lambda=1-\beta$ and $\mu=1$, as listed in Table~\ref{tab:mom-as-ikm}.

\paragraph{Un-normalized momentum.}
The derivation above is for \emph{normalized} momentum, where the coefficients of $m_{t-1}$ and $d_t$ in~\eqref{eqn:heavy-ball-normal} sum to~1.
For the un-normalized variant,
\begin{equation}\label{eqn:un-norm-hb}
\begin{aligned}
    m_t &= \beta_t m_{t-1} + d_t,\\
    x_{t+1} &= x_t - \alpha_t m_t,
\end{aligned}
\end{equation}
the expressions for $\lambda_t$ and $\mu_t$ remain the same as in~\eqref{eqn:laprop-polyak-map}, but the step size correspondence becomes
\begin{equation}\label{eqn:un-norm-correction}
\eta_t = \frac{\alpha_t}{1-\beta_t}.
\end{equation}
This effectively changes the definition of $T_t$ in~\eqref{eqn:one-step-T} in terms of $\alpha_t$ and $\beta_t$.
The same adjustment is needed for modeling other forms of un-normalized momentum as iKM iterations.

\subsection{QHM as Polyak--Nesterov KM iteration}
\label{sec:qhm}

Consider the following algorithm with quasi-hyperbolic momentum (QHM), which extends the formulation of \citet{ma2019qhm} by allowing iteration-dependent momentum parameters:
\begin{equation}\label{eqn:qhm-normalized}
\begin{aligned}
m_t &= \beta_t m_{t-1} + (1-\beta_t)d_t, \\
x_{t+1} &= x_t - \alpha_t \bigl(\gamma_t m_t + (1-\gamma_t)d_t\bigr).
\end{aligned}
\end{equation}
Here we assume $0\leq\beta_t<1$ and $0\leq\gamma_t\leq 1$.
With the definition $T_t(x_t)=x_t-\alpha_t d_t$,
it can be shown (see Appendix~\ref{app:qhm-pnkm}) that the iKM iteration~\eqref{eqn:general-ikm} generates exactly the same sequence $\{x_t\}$ as~\eqref{eqn:qhm-normalized} with the following parametrization:
\begin{equation}\label{eqn:ikm-qhm-map}
\begin{aligned}
\lambda_t
&=1-\beta_t\gamma_t - \frac{\alpha_{t+1}(1-\beta_t)\beta_{t+1}(1-\gamma_{t+1})}{\alpha_t(1-\beta_{t+1})}, \\
\mu_t &=\frac{\alpha_t\beta_t(1-\beta_{t-1})\gamma_t\lambda_t}{\alpha_{t-1}(1-\beta_t)\lambda_{t-1}(1-\lambda_t)}, \\
\nu_t &=\frac{\alpha_t\beta_t(1-\beta_{t-1})(1-\gamma_t)}{\alpha_{t-1}(1-\beta_t)\lambda_{t-1}}.
\end{aligned}
\end{equation}
The above formulas require $\lambda_t\neq 0$ and $\lambda_t\neq 1$ for every $t\geq0$.
In practice we should restrict $0<\lambda_t<1$, although the algebraic relation in~\eqref{eqn:ikm-qhm-map} holds for a broader range.

When the step size and momentum parameters are all constant, we omit the subscript~$t$ and obtain the simplified relations in Table~\ref{tab:mom-as-ikm}:
\begin{equation}\label{eqn:ikm-qhm-constant}
\lambda=1-\beta,\qquad
\mu=\gamma, \qquad
\nu=\frac{\beta(1-\gamma)}{1-\beta}.
\end{equation}
As an example, the pair of QHM momentums $(\beta,\gamma)=(0.99, 0.75)$, which performs very well empirically, translates into the iKM parameters $(\lambda,\mu,\nu)=(0.01,0.75,24.75)$.
Notably $\nu=24.75$ is much larger than~1, and this is indeed supported by the convergence theory of iKM iteration~\citep{Dong2021ConvThmRates}; see discussions at the end of Section~\ref{sec:ikm-basics}.

\paragraph{Nesterov momentum.}
Setting $\gamma_t=\beta_t$ in~\eqref{eqn:qhm-normalized} and~\eqref{eqn:ikm-qhm-map} yields the normalized Nesterov momentum and its corresponding iKM parametrization. With constant parameters $\gamma=\beta$, we have
\begin{equation}\label{eqn:ikm-nesterov-const}
\lambda=1-\beta,\qquad \mu=\nu=\beta,
\end{equation}
which also appears in Table~\ref{tab:mom-as-ikm}.

\subsection{GPA as Polyak--Nesterov KM iteration}
\label{sec:gpa}

The Generalized Primal Averaging (GPA) scheme of~\citet{defazio2025gpa} is a constant-parameter version of a more general form of Nesterov acceleration \citep{Nesterov04book,GhadimiLan2012generic}.
Here we consider the general form with iteration-dependent momentum parameters:
\begin{equation}\label{eqn:gpa}
\begin{aligned}
x_t &= \gamma_t z_t+(1-\gamma_t)w_t,\\
w_{t+1} &= w_t-\alpha_t d_t,\\
z_{t+1} &= \beta_t z_t+(1-\beta_t)w_{t+1},
\end{aligned}
\end{equation}
where $0<\beta_t<1$, $0\leq\gamma_t\leq 1$, and $d_t$ is the update direction evaluated at $x_t$.
With the definition $T_t(x_t)=x_t-\alpha_t d_t$, it can be shown (see Appendix~\ref{app:gpa-pnkm}) that the iKM iteration~\eqref{eqn:general-ikm} generates exactly the same sequence $\{x_t\}$ as~\eqref{eqn:gpa} with the following parametrization:
\begin{equation}\label{eqn:ikm-gpa-map}
\lambda_t=1-\beta_t, \qquad
\mu_t=\frac{\beta_{t-1}(1-\beta_t)\gamma_t}{(1-\beta_{t-1})\beta_t}, \qquad
\nu_t=\frac{\beta_{t-1}(1-\gamma_t)}{1-\beta_{t-1}}.
\end{equation}
When the momentum parameters are all constant, we have the simplified relations
\begin{equation}\label{eqn:ikm-gpa-constant}
\lambda = 1-\beta, \qquad \mu=\gamma, \qquad \nu=\frac{\beta(1-\gamma)}{1-\beta}.
\end{equation}
Notice that these mappings are identical to those in~\eqref{eqn:ikm-qhm-constant} obtained for the QHM momentum.
The correspondence between GPA and iKM is more straightforward than that between QHM and iKM.
In particular, the step size $\alpha_t$ appears in the iteration-dependent relations in~\eqref{eqn:ikm-qhm-map}, but does not appear in~\eqref{eqn:ikm-gpa-map}. As a result, the simplification for GPA in~\eqref{eqn:ikm-gpa-constant} does not require $\alpha_t$ to be constant.

\subsection{LookAhead and DiLoCo}
\label{sec:double-loop}

The LookAhead optimizer of \citet{zhang2019lookahead} has a double-loop structure, where the inner loop can be modeled as~\eqref{eqn:inner-opt} with $N_t>1$ and each iteration of the outer loop can be written as
\begin{align*}
T_t(x_t) &= \texttt{InnerOptimizer}(x_t, N_t), \\
x_{t+1} &= (1-\lambda_t) x_t + \lambda_t T_t (x_t).
\end{align*}
This is precisely the stochastic (non-inertial) KM iteration in~\eqref{eqn:stoch-km}.

We next explain how DiLoCo \citep{douillard2024diloco} can be viewed through this lens.
DiLoCo adopts a double-loop structure with un-normalized Nesterov momentum in the outer loop:
\begin{equation}\label{eqn:diloco}
\begin{aligned}
    m_t &= \beta m_{t-1} + \Delta_t,\\
    x_{t+1} &= x_t - \alpha_t (\beta m_t + \Delta_t),
\end{aligned}
\end{equation}
where $\Delta_t$ combines updates from~$k$ distributed workers, each running a local optimizer initialized at~$x_t$ for  $N_t\geq 1$ steps,
over its own dataset $\mathcal{D}_i$. Specifically,
\begin{equation}\label{eqn:diloco-Delta}
\Delta_t = x_t - \frac{1}{k} \sum_{i=1}^k x_{t+1}^{(i)}, \qquad
x_{t+1}^{(i)} = \texttt{LocalOptimizer}(x_t, N_t, \mathcal{D}_i)
\quad\text{for}\quad i=1,\ldots,k.
\end{equation}
While DiLoCo was proposed for distributed training at the beginning, its single-worker variant ($k=1$) can outperform a highly tuned, standalone inner optimizer \citep{kallusky2025snoo}.

Following the discussion on un-normalized momentum at the end of Section~\ref{sec:heavy-ball}, specifically~\eqref{eqn:un-norm-correction},
we need to define
\[
T_t(x_t)=x_t - \frac{\alpha_t}{1-\beta}\Delta_t,
\]
where $\Delta_t$ is given in~\eqref{eqn:diloco-Delta}.
Then DiLoCo becomes a special case of the iKM iteration~\eqref{eqn:general-ikm} under the parametrization in~\eqref{eqn:ikm-qhm-map}, with constant parameters $\beta=\gamma$.
When $\alpha_t$ is also a constant, as done by \citet{douillard2024diloco}, we have $\lambda=1-\beta$ and $\mu=\nu=\beta$, the same as in~\eqref{eqn:ikm-nesterov-const}.

\subsection{EMA-Nesterov as Reflected KM}
\label{sec:ema-nesterov}

More recently,~\cite{yau2026emanesterov} proposes the EMA-Nesterov algorithm that applies a combination of the Nesterov momentum and exponential moving average to any inner optimizer.
Allowing time-varying momentum parameters, EMA-Nesterov becomes:
\begin{equation}\label{eqn:ema-nesterov}
\begin{aligned}
x_t &= w_{t} + \kappa_t m_t,\\
w_{t+1} &= \texttt{InnerOptimizer}(x_t, N_t),\\
m_{t+1} &= \beta_t m_{t} + (1-\beta_t)(w_{t+1} - w_{t}),
\end{aligned}
\end{equation}
where $\kappa_t \geq 0 $ and $0 \leq \beta_t < 1$.
With the definition $T_t(x_t) = \texttt{InnerOptimizer}_{t} (x_t, N_t)$, we show in Appendix~\ref{app:ema-nesterov-pnkm} that the reflected KM iteration, i.e.,~\eqref{eqn:general-ikm} with $\mu_t = 0$, generates exactly the same sequence $\{x_t\}$ as~\eqref{eqn:ema-nesterov} with the following parametrization:
\begin{equation}\label{eqn:ema-nesterov-rkm-map}
\lambda_t = 1-\frac{\beta_{t+1}(1-\beta_t)}{1-\beta_{t+1}},\qquad
\mu_t = 0, \qquad
\nu_t = \frac{(1-\beta_{t-1})\bigl(\beta_t+(1-\beta_t)\kappa_t\bigr)}{1-2\beta_t+\beta_{t-1}\beta_t}.
\end{equation}
When all the parameters are constant, the relation simplifies to:
\begin{equation}\label{eqn:ema-nesterov-rkm-constant-map}
\lambda = 1-\beta,\quad
\mu = 0, \quad
\nu = \kappa + \frac{\beta}{1-\beta},
\end{equation}
where $\nu$ is free to take values well exceeding $1$.

\section{The momentum of momentum (M2) optimizer}
\label{sec:M2}

We have seen that the iKM iteration~\eqref{eqn:general-ikm} is a general framework that includes optimizers with different forms of momentum as special cases and naturally accommodates an arbitrary inner optimizer in a double-loop setting.
In this section, we reverse the direction by deriving an optimizer of conventional form that is equivalent to the general iKM iteration.

\begin{algorithm}[t]
\caption{Momentum of Momentum (M2) optimizer}
\label{alg:M2}
\begin{algorithmic}[0]
\setstretch{1.3}
\smallskip
\State \textbf{input:} initial point $x_0$, inner optimization steps $N_t$,
adapted iKM schedules $\lambda_t$, $\omega_t$ and $\nu_t$.
\State \textbf{initialize:} $m_{-1} = \Delta_0$ (done in first iteration after computing $\Delta_0$)
\For{$t=0,1,2,\ldots$}
    \State $T_t(x_t) = \texttt{InnerOptimizer}(x_t, N_t)$
    \State $\Delta_t=x_t-T_t(x_t)$
    \State $m_t=\omega_t\, m_{t-1}+\lambda_t \Delta_t$ \Comment{Connection to iKM: $\omega_t=(1-\lambda_t)\mu_t+\lambda_t\nu_t$}
    \State $x_{t+1} = x_t-\bigl(m_t + \nu_t(m_t- m_{t-1})\bigr)$ \Comment{Simplified under the assumption $\nu_{t+1}\approx\nu_t$\,}
\EndFor
\end{algorithmic}
\end{algorithm}

We adopt the model of $T_t$ as an inner optimizer given in~\eqref{eqn:inner-opt} and define $\Delta_t := x_t - T_t(x_t)$.
We show (in Appendix~\ref{app:M2-derivation}) that the following algorithm generates the identical sequence $\{x_t\}$ as the general iKM iteration~\eqref{eqn:general-ikm}:
\begin{equation}\label{eqn:full-m2}
\begin{aligned}
m_t &= \bigl((1-\lambda_t)\mu_t + \lambda_t \nu_t\bigr)m_{t-1} + \lambda_t \Delta_t,\\
x_{t+1} &= x_t - (m_t + \nu_{t+1}m_t - \nu_t m_{t-1}).
\end{aligned}
\end{equation}
For convenience, we define a new parameter $\omega_t$ as
\begin{equation}\label{eqn:omega-def}
\omega_t = (1-\lambda_t)\mu_t + \lambda_t \nu_t.
\end{equation}
Together with the approximation $\nu_{t+1}\approx\nu_t$, we arrive at the following simplification of~\eqref{eqn:full-m2}:
\begin{equation}\label{eqn:simple-m2}
\begin{aligned}
m_t &= \omega_t\,m_{t-1} + \lambda_t \Delta_t,\\
x_{t+1} &= x_t - \bigl(m_t + \nu_t(m_t - m_{t-1})\bigr).
\end{aligned}
\end{equation}
Since the update of $x_t$ takes the form of momentum of momentum, we name it the M2 optimizer.
A complete description is given in Algorithm~\ref{alg:M2}.

While $\lambda_t$ and $\omega_t$ generally take values between $0$ and $1$, the parameter $\nu_t$ can far exceed $1$.
For example, in our numerical experiments in Section~\ref{sec:experiments}, one instance of the M2 algorithm sets $\nu_t$ as large as $109.9$.
Because the wide range of~$\nu_t$ complicates parameter tuning, we instead sweep the parameters $(\lambda_t,\omega_t,\mu_t)$, which are all within $[0,1]$,
and then recover $\nu_t$ via the following formula:
\[
\nu_t = \frac{\omega_t - (1-\lambda_t)\mu_t}{\lambda_t}.
\]

When the parameters $\lambda_t$, $\mu_t$ and $\nu_t$ are constant, the M2 optimizer recovers different momentum optimizers listed in Table~\ref{tab:mom-as-ikm} as discussed in Section~\ref{sec:opt-as-ikm}.
The only difference here is that the step size~$\alpha_t$ is assimilated into $\Delta_t=x_t - T_t(x_t)=\alpha_t g_t$.
As an example, we consider the setting of QHM with the parameters related through~\eqref{eqn:ikm-qhm-constant}.
In this case, we have $\lambda=1-\beta$, $\omega=\beta$ and
\[
m_t+\nu_t(m_t-m_{t-1})=m_t+\frac{\beta(1-\gamma)}{1-\beta}(m_t-m_{t-1}) = \gamma m_t + (1-\gamma) \Delta_t.
\]
Therefore the M2 optimizer~\eqref{eqn:simple-m2} recovers QHM in Table~\ref{tab:mom-as-ikm} with $\alpha_t=1$ and $g_t$ replaced by $\Delta_t$.

\subsection{Optimal parameter schedule and its adaptation}
\label{sec:M2-schedule}

The full potential of the iKM framework~\eqref{eqn:general-ikm} comes with iteration-dependent scheduling of the parameters $\lambda_t$, $\mu_t$ and $\nu_t$.
In general, simultaneous scheduling of multiple parameters for obtaining the best performance of an algorithm is very difficult.
Luckily for the iKM iteration, \cite{yang2026stochastic} developed a simple procedure to construct a joint schedule of $\{\lambda_t,\mu_t,\nu_t\}$ that achieves near-optimal sample complexity; see the summary in Section~\ref{sec:stoch-ikm}.

\begin{figure}[!t]
    \centering
    \includegraphics[width=0.9\textwidth]{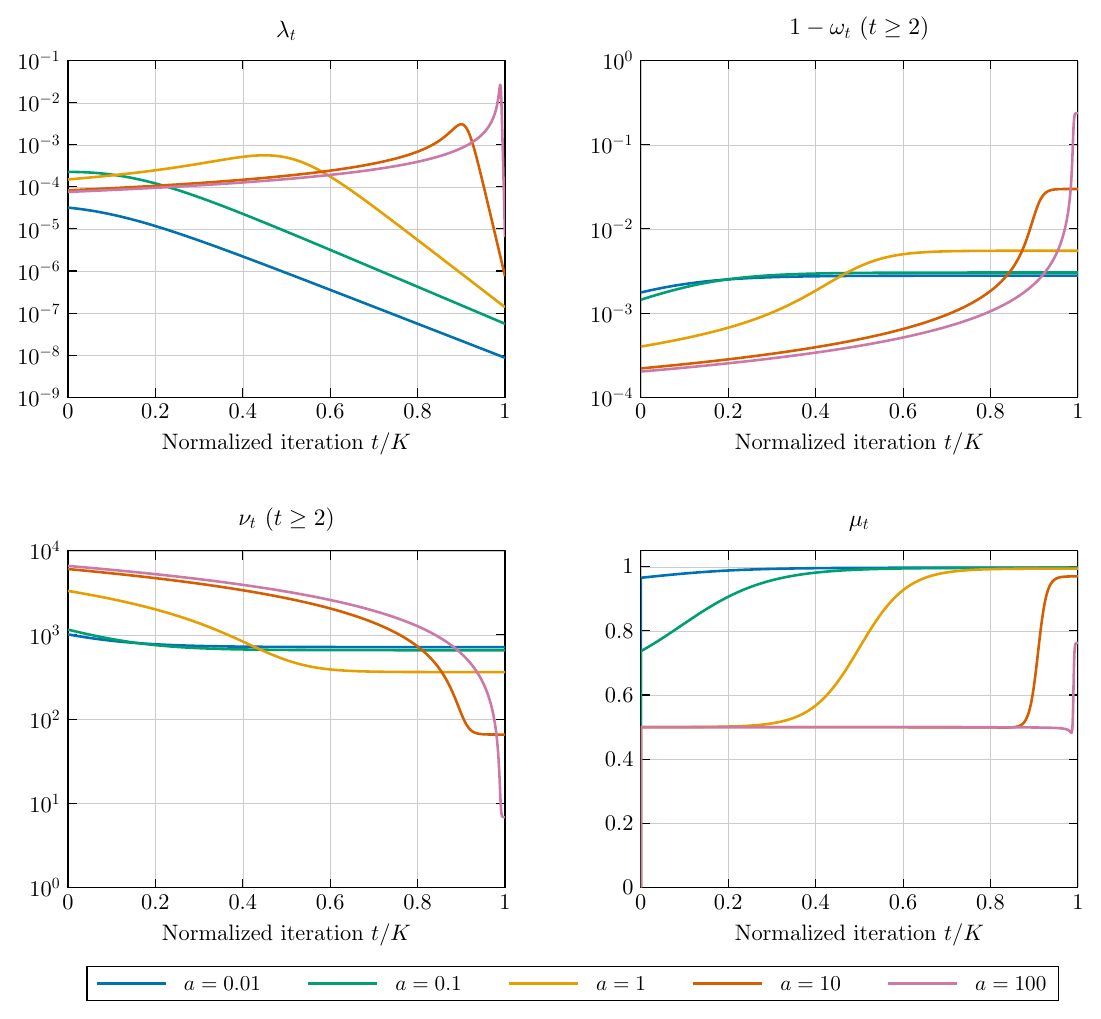}
    \caption{Theoretically optimal schedules for the Polyak--Nesterov iKM parameters $\lambda_t$, $\nu_t$, and $\mu_t$, and the resulting M2 momentum coefficient $\omega_t=(1-\lambda_t)\mu_t+\lambda_t\nu_t$, with iteration horizon $K=10^4$ and $a\in\{0.01,0.1,1,10,100\}$. The horizontal coordinate is $t/K$. The $\lambda_t$, $1-\omega_t$ and $\nu_t$ panels use logarithmic scales.
    The initial coefficients are $\mu_1=\nu_1=\omega_1=0$.}
\label{fig:stochastic-ikm-softplus}
\end{figure}

Suppose the total number of steps we want to run the iKM iteration is~$K$.
The construction of \cite{yang2026stochastic} is as follows.
\begin{enumerate}
\item Pick a single, tunable parameter $a$ satisfying
$0 < a \leq K \log 2/\log K - 1$.
\item Construct an auxiliary softplus sequence $\{s_t\}_{t=0}^K$ as
\begin{equation}
 s_t=s_t(a) \coloneqq \log\!\left(1+K^{a-(a+1)t/K}\right), \qquad 0\leq t\leq K,
 \label{eq:exact-smooth-omega}
\end{equation}
and then the intermediate variables $r_t$ and $u_t$ as
\[
r_t=r_t(a)\coloneqq 2\left(\frac{s_{t-1}}{s_t}-1\right),
 \qquad
u_t=u_t(a)\coloneqq \frac{3r_t}{2(1+r_t)(2+r_t)}, \qquad 1\leq t\leq K.
\]
\item Set the parameters $\mu_t$, $\nu_t$ and $\lambda_t$ for the Polyak--Nesterov KM iteration~\eqref{eqn:general-ikm} as follows:
\begin{equation}
 \begin{aligned}
 \nu_1&=0,\qquad
 \nu_t=\frac4{3r_{t-1}},\qquad 2\leq t\leq K,\\[1mm]
 \lambda_t&=\frac{K r_t s_{t-1}}
 {4(1+1/a)s_0}\,u_t,\qquad
 \mu_t=\frac{u_t-\lambda_t}{1-\lambda_t}\,\nu_t,
 \qquad1\leq t\leq K.
 \end{aligned}
 \label{eq:exact-smooth-ikm-parameters}
\end{equation}
\end{enumerate}
Notice that the constructed sequences depend not only on the fraction of progress $t/K$ but also on~$K$ itself. Figure~\ref{fig:stochastic-ikm-softplus} illustrates the constructed schedules for five different values of~$a$ with an iteration horizon of $K=10^4$. We choose this horizon to match the order of magnitude of our numerical experiments in Section~\ref{sec:experiments} (e.g., $K=20{,}352$ for DeepSeek 600M).
Additional schedules for $K=10^2$ and $K=10^6$ are provided in Appendix~\ref{app:softplus} to illustrate the difference caused by a different horizon.
According to the convergence rate in~\eqref{eqn:residue-error-rate}, it is beneficial to choose a relatively small~$a$ if the noise level~$\sigma$ or the accumulated bias $B_K$ of the stochastic operator $T_t$ is large.
In addition, we observe that the optimal $\nu_t$ schedule is much larger than~1 for most of the iterations.

Although this construction achieves near-optimal sample complexity, directly applying the theoretical schedule performs poorly in practice. Because the complexity bound hides potentially large constants and the assumptions on $T_t$ need not hold, the raw sequence values can fall outside the effective range in practice. To make the schedule practical, we preserve the shape of the softplus sequence but linearly rescale it to a target range around tuned constant base parameters $(\lambda_{\mathrm{base}}, \omega_{\mathrm{base}}, \nu_{\mathrm{base}})$.
Take $\lambda$ as an example. Let $\lambda_{\max}$ and $\lambda_{\min}$ denote the largest and smallest values in the theoretical sequence $\lambda_t$. We linearly map $\lambda_t$ onto a multiplier interval $[\ell_\lambda, h_\lambda]$ and multiply by its base value $\lambda_{\mathrm{base}}$ to obtain the practical schedule $\widehat \lambda_t$:
\begin{equation}\label{eqn:exp5-softplus-ranges}
\widehat \lambda_t=\lambda_{\mathrm{base}}\left(\ell_\lambda+(h_\lambda-\ell_\lambda)\frac{ \lambda_t- \lambda_{\min}}{\lambda_{\max}-\lambda_{\min}}\right).
\end{equation}
We apply the same transformation to $1-\omega_t$ and $\nu_t$ to derive practical schedules $1-\widehat \omega_t$ and $\widehat \nu_t$, using the shared $a$ and respective base values and multiplier ranges.
We demonstrate the effectiveness of the adapted schedule in Section~\ref{sec:exp-schedule}.

\section{Experiments}
\label{sec:experiments}

In this section, we investigate the performance of iKM iterations for training large language models by instantiating M2 (Algorithm~\ref{alg:M2}) with three different inner optimizers: RMSProp, AdamW, and Muon.
We focus on the task of pretraining a 654M-parameter (391.3M excluding embedding and output layers) DeepSeek-V3 model~\citep{deepseekai2025deepseekv3technicalreport} on FineWeb-Edu~\citep{lozhkov2024fineweb-edu} for 20{,}352 inner-optimizer steps ($\approx 8\text{B}$ tokens). Training uses a sequence length of 4096, a global batch size of 96, and 320 held-out validation batches, executing on a single node equipped with eight H100 GPUs.
To test scalability, we also pretrain 1B, 2B, and 4B models using one, two, and four eight-GPU nodes, respectively.
For evaluation, we report training loss (per-token cross-entropy loss in natural log units), training bits-per-byte (BPB), and validation BPB during training and at the final checkpoint (lower is better for all metrics) across three distinct initialization seeds,
where BPB is calculated as
$$
\text{BPB} = \frac{\text{cross-entropy loss (nats/token)}}{\ln 2 \cdot  \text{bytes-per-token}}.
$$

We first consider the single-loop setting ($N_t=N=1$ for the inner optimizers) with constant parameters $(\lambda, \omega, \nu)$.
For each inner optimizer, we compare four algorithmic configurations:
\begin{enumerate}[label=(\roman*)]\itemsep 2pt
\item the standalone inner optimizer ($\lambda=1$, $\omega=\nu=0$);
\item the Polyak KM iteration ($\nu=0$);
\item the Nesterov KM iteration ($\omega=\nu$);
\item and the general Polyak--Nesterov KM iteration ($\lambda \in (0, 1], \, \omega \in [0,1], \, \nu\geq 0$).
\end{enumerate}
Throughout the experiments, we vary only the outer M2 parameters and keep the inner-optimizer configurations fixed (including a learning rate schedule with a 2{,}000-step warmup and cosine decay to zero).
Following the discussion in Section~\ref{sec:M2}, we sweep over $(\lambda, \omega, \mu)$, which are all within $[0,1]$, using a single seed, and recover $\nu = \frac{\omega - (1 - \lambda)\mu}{\lambda}$. The optimal M2 parameters (denoted by $*$) are then evaluated across three independent random seeds.
Our study on single-loop optimizers focuses on four key dimensions:
\begin{enumerate}[label=(\alph*)] \itemsep 2pt
\item \textbf{Acceleration} (Section~\ref{sec:exp-acc}): speedup achieved over each standalone inner optimizer;
\item \textbf{Robustness} (Section~\ref{sec:exp-robust}): tolerance to sub-optimal inner-optimizer parameters;
\item \textbf{Sensitivity} (Section~\ref{sec:exp-sensitivity}): stability across outer parameter choices;
\item \textbf{Scalability} (Section~\ref{sec:exp-scale}): consistent improvement across increasing model sizes.
\end{enumerate}

Then, in Section~\ref{sec:exp-loop}, we compare single-loop versus double-loop M2 optimizers under a fixed budget of inner-optimizer steps. Both settings follow Algorithm~\ref{alg:M2} presented in Section~\ref{sec:double-loop}. The only difference is the value of $N_t$ (whether $N_t=N=1$ or $N_t=N>1$) in the definition of the operator $T$.

Finally, in Section~\ref{sec:exp-schedule}, we move beyond constant schedules and allow the M2 parameters to vary over time.
We show that M2 equipped with the adapted schedule described in~\ref{sec:M2-schedule} can outperform its counterpart with best-tuned constant parameters across extended training horizons.

\subsection{Acceleration across inner optimizers}
\label{sec:exp-acc}

\begin{figure}[t]
    \centering
    \includegraphics[width=\textwidth]{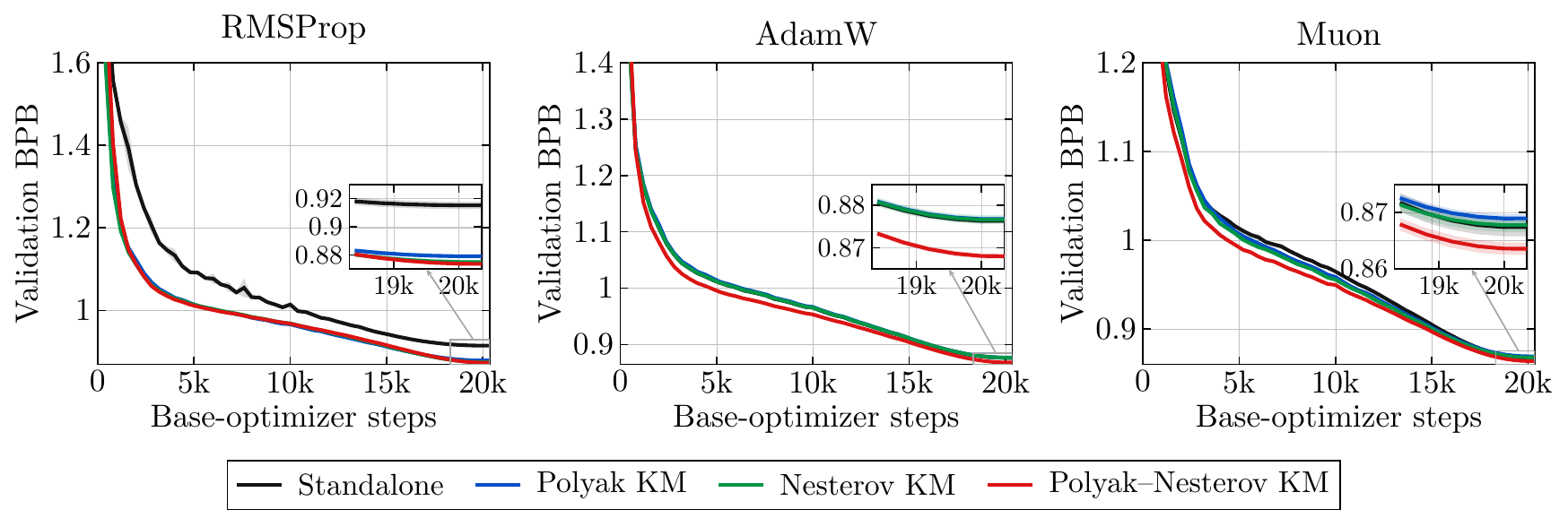}
    \caption{Validation BPB during training for M2 with inner optimizers RMSProp, AdamW, and Muon. Lines show three-seed means; bands show one sample standard deviation.}
    \label{fig:exp1-validation-bpb}
\end{figure}

We apply single-loop M2 (Algorithm~\ref{alg:M2} with $N_t=N=1$) with three iKM variants (Polyak KM, Nesterov KM, and Polyak--Nesterov KM) on top of different inner optimizers (RMSProp, AdamW and Muon). Convergence speedup is then measured via the reduction in validation BPB after a fixed number of training steps. Figure~\ref{fig:exp1-validation-bpb} presents the validation BPB curves, and Table~\ref{tab:exp1-final-losses} reports the final BPB values, both under the optimally swept M2 parameters $(\lambda^*, \omega^*, \nu^*)$. Polyak--Nesterov KM achieves the lowest final validation BPB across all three inner optimizers. It improves on the standalone baselines by $4.5\%$ (RMSProp), $1.0\%$ (AdamW), and $0.4\%$ (Muon),
with the largest improvement on the weakest inner optimizer, RMSProp.
For AdamW and Muon, the Polyak--Nesterov KM loss curve drops below all others within the first 1{,}000 steps and remains lowest thereafter. For RMSProp, all three iKM variants separate from the standalone baseline early and track each other closely, with Polyak--Nesterov KM taking the lead after step 18{,}800.

\begin{table}[H]
    \centering
    \setlength{\abovecaptionskip}{0pt}
    \setlength{\belowcaptionskip}{6pt}
    \fontsize{9.5}{11.5}\selectfont
    \setlength{\tabcolsep}{1pt}
    \caption{Final metrics of single-loop M2 averaged over three seeds at the optimally swept M2 parameters $(\lambda^*,\omega^*, \nu^*)$ and corresponding iKM parameter $\mu^*$. \textemdash{} indicates that $\mu$ can take any arbitrary value for the standalone rows ($\lambda=1$). $\mu>1$ occurs when $\lambda/(1-\omega)>1/(1-\nu)$. Across all three inner optimizers, Polyak--Nesterov KM selects $\lambda^*$ near $0$, $\omega^*$ near $1$ and $\nu^*>1$, favoring past momentum over the current update $\Delta_t$. In contrast, for AdamW and Muon, Polyak KM and Nesterov KM revert to  $\lambda^*$ near $1$ and $\omega^*$ near $0$, closely resembling their standalone baselines.
    }
    \label{tab:exp1-final-losses}
    \begin{tabular*}{\linewidth}{@{\extracolsep{\fill}}lcccc@{\hspace{4pt}}cc@{\hspace{4pt}}cc@{\hspace{4pt}}cc@{}}
        \toprule
        \multirow{2}{*}{Optimizer} & \multirow{2}{*}{$\lambda^*$} & \multirow{2}{*}{$\omega^*$} & \multirow{2}{*}{$\nu^*$} & \multirow{2}{*}{$\mu^*$} & \multicolumn{2}{c}{Train Loss} & \multicolumn{2}{c}{Train BPB} & \multicolumn{2}{c}{Val BPB} \\
        \cmidrule(lr){6-7}\cmidrule(lr){8-9}\cmidrule(lr){10-11}
         &  &  &  & &  Mean & SD & Mean & SD & Mean & SD \\
        \midrule
        \cosinetablerows{tables/exp1_final_metrics_rows.tex}
        \bottomrule
    \end{tabular*}
\end{table}

\subsection{Robustness to the inner learning rate}
\label{sec:exp-robust}

Next, we investigate robustness of single-loop M2 (Algorithm~\ref{alg:M2} with $N_t=N=1$) to sub-optimal inner-optimizer parameters by varying the peak inner learning rate $\eta_{\max} \in \{10^{-4}, 10^{-3}, 10^{-2}, 10^{-1}\}$ (a cosine learning rate decay schedule is applied on top of $\eta_{\max}$). For each variant, we fix $\lambda + \omega = 1$ so that the update step length is solely determined by the inner learning rate. We sweep $\lambda$ and $\nu$ once at $\eta_{\max}=10^{-2}$ using a single seed, then reuse that exact configuration across all other $\eta_{\max}$ values without re-tuning.

\begin{figure}[t]
    \centering
    \includegraphics[width=\textwidth]{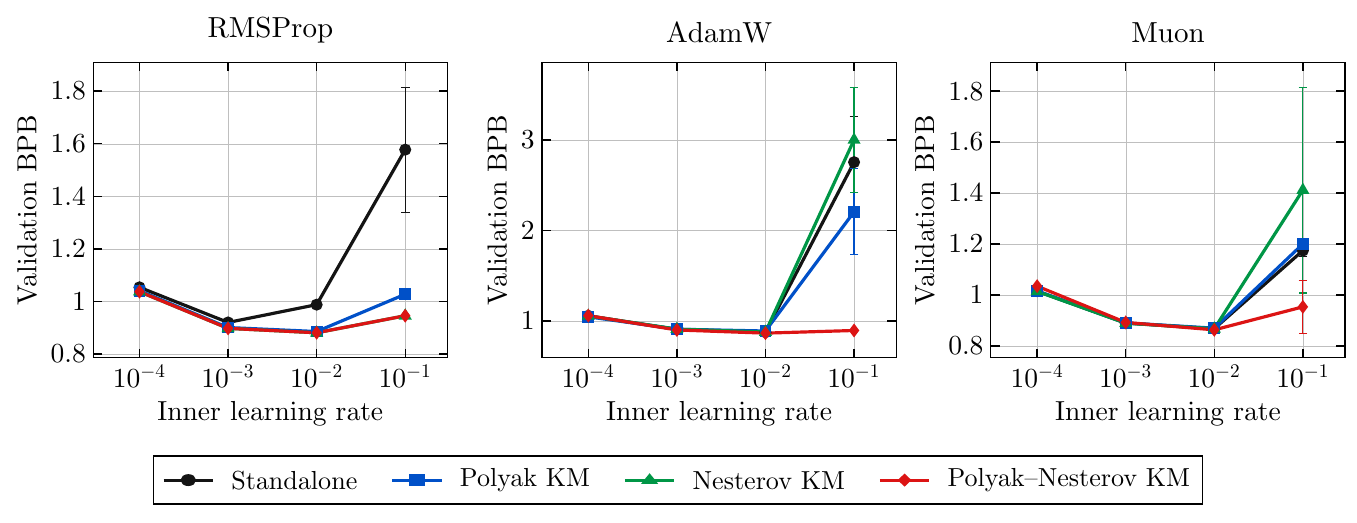}
    \caption{Final validation BPB versus peak inner learning rate at step 20{,}352 averaged over three seeds; error bars show one sample standard deviation.}
    \label{fig:exp2-inner-lr}
\end{figure}

\begin{table}[H]
    \centering
    \setlength{\abovecaptionskip}{0pt}
    \setlength{\belowcaptionskip}{6pt}
    \fontsize{8.5}{10.5}\selectfont
    \setlength{\tabcolsep}{0.5pt}
    \caption{Final validation BPB of M2 at step 20{,}352 at fixed $\lambda+\omega=1$ (normalized momentum) and optimally swept iKM parameters $(\lambda,\nu,\mu)$; $\omega=1-\lambda$ is omitted.
    Values are means and sample standard deviations over three initialization seeds. }
    \label{tab:exp2-swept-val-bpb}
    \begin{tabular*}{\linewidth}{@{\extracolsep{\fill}}lccc@{\hspace{4pt}}cc@{\hspace{4pt}}cc@{\hspace{4pt}}cc@{\hspace{4pt}}cc@{}}
        \toprule
        \multirow{2}{*}{Optimizer} & \multirow{2}{*}{$\lambda$} & \multirow{2}{*}{$\nu$} & \multirow{2}{*}{$\mu$} & \multicolumn{2}{c}{$\eta=10^{-4}$} & \multicolumn{2}{c}{$\eta=10^{-3}$} & \multicolumn{2}{c}{$\eta=10^{-2}$} & \multicolumn{2}{c}{$\eta=10^{-1}$} \\
        \cmidrule(lr){5-6}\cmidrule(lr){7-8}\cmidrule(lr){9-10}\cmidrule(lr){11-12}
         &  &  &  & Mean & SD & Mean & SD & Mean & SD & Mean & SD \\
        \midrule
        \cosinetablerows{tables/exp2_val_bpb_reparam_rows.tex}
        \bottomrule
    \end{tabular*}
\end{table}

Figure~\ref{fig:exp2-inner-lr} and Table~\ref{tab:exp2-swept-val-bpb} show the final validation BPB across different inner learning rates. The Polyak--Nesterov KM remains stable across all settings. Its stabilizing effect is most pronounced at an aggressively large learning rate $\eta_{\max}=10^{-1}$, where it reduces final validation BPB relative to the standalone optimizer by $40\%$ (RMSProp), $68\%$ (AdamW) and $19\%$ (Muon).

\subsection{Polyak--Nesterov KM parameter sensitivity}
\label{sec:exp-sensitivity}

We next examine sensitivity of single-loop M2 (Algorithm~\ref{alg:M2} with $N_t=N=1$) to the parameters $(\lambda, \omega, \nu)$. First, we vary $(\omega,\mu)$ (we focus on $\mu$ rather than $\nu$ here because $\mu \in [0,1]$) while setting $\lambda = 1-\omega$. Under this constraint, the resulting momentum $m_t$ is a convex combination of the previous momentum $m_{t-1}$ and current update $\Delta_t$. Therefore, the momentum magnitude remains on the same scale as $\Delta_t$'s. Next we vary $\lambda$ and fix $(\omega,\nu)$ without the restriction of $\lambda + \omega = 1$.

\begin{figure}[H]
    \centering
    \includegraphics[width=\textwidth]{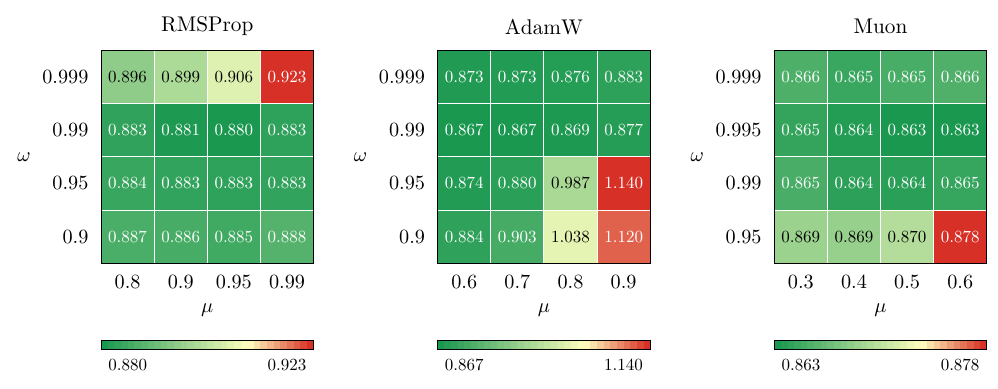}
    \caption{Three-seed mean validation BPB at step 20{,}352 over the sampled $(\omega,\mu)$ cells at $\lambda+\omega=1$. Each panel uses its own color scale; lower is better. The same results in the $(\omega,\nu)$ coordinates with $\nu=\tfrac{\omega-(1-\lambda)\mu}{\lambda}$ appear in Appendix~\ref{app:exp3-sensitivity}.
    }
    \label{fig:exp3-sensitivity-mu}
\end{figure}

\paragraph{$(\omega, \mu)$ sensitivity.}
We set $\lambda=1-\omega$ and report the final validation BPB at the various $(\omega,\mu)$ pairs around the optimally swept values in Figure~\ref{fig:exp3-sensitivity-mu}. Across all three inner optimizers, Polyak--Nesterov KM is largely insensitive to parameter choice: $15$ of $16$ RMSProp configurations beat the standalone baseline, and $12$ of $16$ Muon configurations outperform the standalone Muon. For AdamW, fewer configurations ($7$ of $16$) beat the standalone baseline, primarily because we sweep a wider parameter range. Overall, Polyak--Nesterov KM performs strongly across a broad region of $(\omega, \mu)$ values, making it easy to tune in practice.

\paragraph{$\lambda$ sensitivity.}
With $(\omega,\nu)=(\omega^*,\nu^*)$ fixed at their optimally swept values in Table~\ref{tab:exp1-final-losses}, Table~\ref{tab:exp1-alpha-sensitivity} reports the validation BPB at $\lambda\in\{0.25,0.5,1,1.5,2\}\lambda^*$. For $\lambda \in [0.5\lambda^*, 2\lambda^*]$, validation BPB stays within $0.003$ of the $\lambda^*$ baseline for RMSProp and AdamW, and within $0.005$ for Muon. In contrast, setting $\lambda = 0.25\lambda^*$ increases validation BPB by $0.012$--$0.019$. Thus, choosing $\lambda$ too small degrades performance, whereas overshooting $\lambda^*$ by up to $2\times$ remains safe.

\begin{table}[H]
\bigskip
    \centering
    \setlength{\abovecaptionskip}{0pt}
    \setlength{\belowcaptionskip}{6pt}
    \fontsize{9.5}{11.5}\selectfont
    \setlength{\tabcolsep}{1pt}
    \renewcommand{\arraystretch}{1.05}
    \caption{Validation BPB at step 20{,}352 across the $\lambda$ sweep, at fixed $(\omega,\nu)=(\omega^*,\nu^*)$. The reference $(\lambda^*,\omega^*,\nu^*,\mu^*)$ is the selected P--N KM configuration in Table~\ref{tab:exp1-final-losses}. Values are means and standard deviations over three initialization seeds. $\ddagger$ marks a cell with negative $\mu=(\omega-\lambda\nu)/(1-\lambda)=-0.05$. M2's update uses $\nu$ alone and is still defined there.}
    \label{tab:exp1-alpha-sensitivity}
    \begin{tabular*}{\linewidth}{@{\extracolsep{\fill}}lcccc@{\hspace{4pt}}cc@{\hspace{4pt}}cc@{\hspace{4pt}}cc@{\hspace{4pt}}cc@{\hspace{4pt}}cc@{}}
        \toprule
        \multirow{2}{*}{Inner optimizer} & \multirow{2}{*}{$\lambda^*$} & \multirow{2}{*}{$\omega^*$} & \multirow{2}{*}{$\nu^*$} & \multirow{2}{*}{$\mu^*$} & \multicolumn{2}{c}{$\lambda=0.25\lambda^*$} & \multicolumn{2}{c}{$\lambda=0.5\lambda^*$} & \multicolumn{2}{c}{$\lambda=\lambda^*$} & \multicolumn{2}{c}{$\lambda=1.5\lambda^*$} & \multicolumn{2}{c}{$\lambda=2\lambda^*$} \\
        \cmidrule(lr){6-7}\cmidrule(lr){8-9}\cmidrule(lr){10-11}\cmidrule(lr){12-13}\cmidrule(lr){14-15}
         &  &  &  & &  Mean & SD & Mean & SD & Mean & SD & Mean & SD & Mean & SD \\
        \midrule
        \cosinetablerows{tables/exp3_alpha_reparam_rows.tex}
        \bottomrule
    \end{tabular*}
\end{table}

\subsection{Scale transfer over model sizes}
\label{sec:exp-scale}

\begin{figure}[H]
    \centering
    \includegraphics[width=\textwidth]{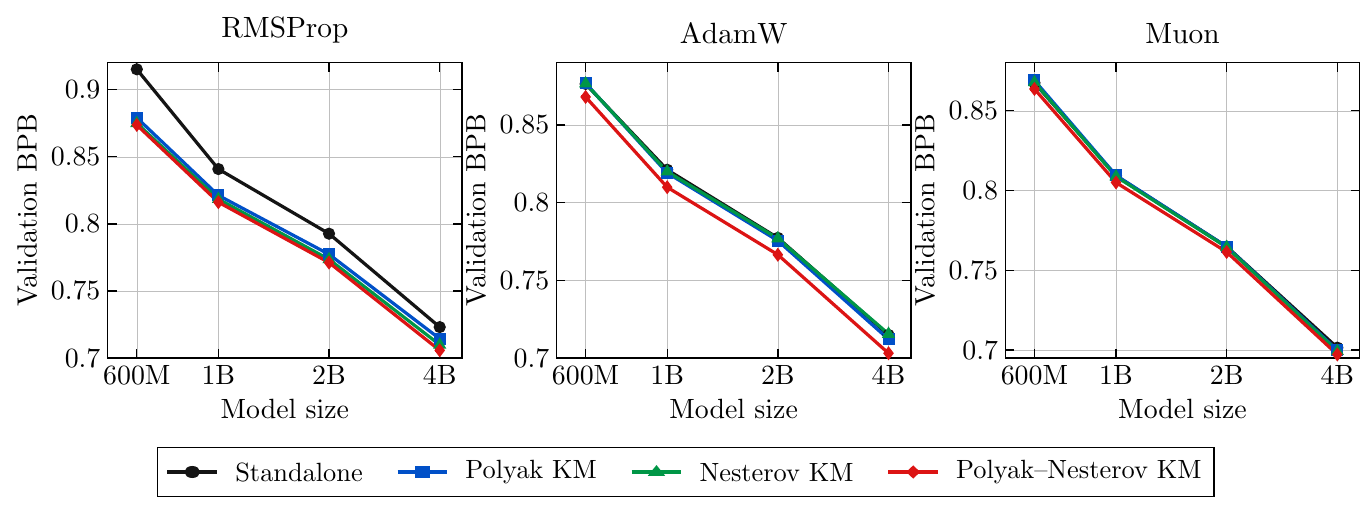}
    \caption{Final validation BPB across model sizes averaged over three seeds; error bars show one sample standard deviation.}
    \label{fig:exp4-scale-transfer}
\end{figure}

To evaluate scalability, we test whether the iKM improvements at 600M transfer to 1B, 2B, and 4B models (trained for 40{,}704, 53{,}408, and 86{,}480 steps, respectively). To isolate the effect of the outer loop, we freeze all M2 parameters at their optimal 600M settings ($(\lambda^*,\omega^*,\nu^*)$ from Table~\ref{tab:exp1-final-losses}). Only the inner learning rate, step budget, and system hardware scale with model size. As shown in Figure~\ref{fig:exp4-scale-transfer} and Table~\ref{tab:exp4-scale-transfer}, Polyak--Nesterov KM has the lowest mean validation BPB at every model size for RMSProp, AdamW, and Muon, even though its parameters are tuned only at 600M. Its improvement over the standalone optimizer shrinks with size for RMSProp ($4.5\%$ at 600M to $2.4\%$ at 4B) but is largest at 4B for AdamW ($1.0\%$ at 600M to $1.7\%$ at 4B) and Muon ($0.4\%$ to $0.6\%$).

\begin{table}[H]
    \centering
    \setlength{\abovecaptionskip}{0pt}
    \setlength{\belowcaptionskip}{6pt}
    \fontsize{9.5}{11.5}\selectfont
    \setlength{\tabcolsep}{1pt}
    \renewcommand{\arraystretch}{1.0}
    \caption{Final validation BPB across model sizes. Values are means and sample standard deviations over three distinct initialization seeds. \textemdash{} marks $\mu$, which is undefined for the standalone rows ($\lambda=1$). }
    \label{tab:exp4-scale-transfer}
    \begin{tabular*}{\linewidth}{@{\extracolsep{\fill}}lcccc@{\hspace{4pt}}cc@{\hspace{4pt}}cc@{\hspace{4pt}}cc@{\hspace{4pt}}cc@{}}
        \toprule
        \multirow{2}{*}{Algorithm} & \multirow{2}{*}{$\lambda$} & \multirow{2}{*}{$\omega$} & \multirow{2}{*}{$\nu$} & \multirow{2}{*}{$\mu$} & \multicolumn{2}{c}{600M} & \multicolumn{2}{c}{1B} & \multicolumn{2}{c}{2B} & \multicolumn{2}{c}{4B} \\
        \cmidrule(lr){6-7}\cmidrule(lr){8-9}\cmidrule(lr){10-11}\cmidrule(lr){12-13}
         &  &  &  & &  Mean & SD & Mean & SD & Mean & SD & Mean & SD \\
        \midrule
    \cosinetablerows{tables/exp4_val_bpb_rows.tex}
        \bottomrule
    \end{tabular*}
\end{table}

\subsection{Single versus double loop in M2}
\label{sec:exp-loop}
\label{subsec:exp-loop}
\label{subsec:exp5-single-double}

We compare double-loop M2 ($N>1$) against its single-loop baseline ($N=1$) under a fixed budget of 20{,}352 inner-optimizer steps. Increasing $N$ forms a better inner update direction, but it also reduces the number of outer iKM iterations. To understand this trade-off, we examine both the performance improvement when the iKM parameters are independently tuned for each $N$, and the sensitivity to~$N$ when transferring fixed baseline parameters $(\lambda^*, \omega^*, \nu^*)$ tuned at $N=1$.

\begin{figure}[H]
    \centering
    \includegraphics[width=\textwidth]{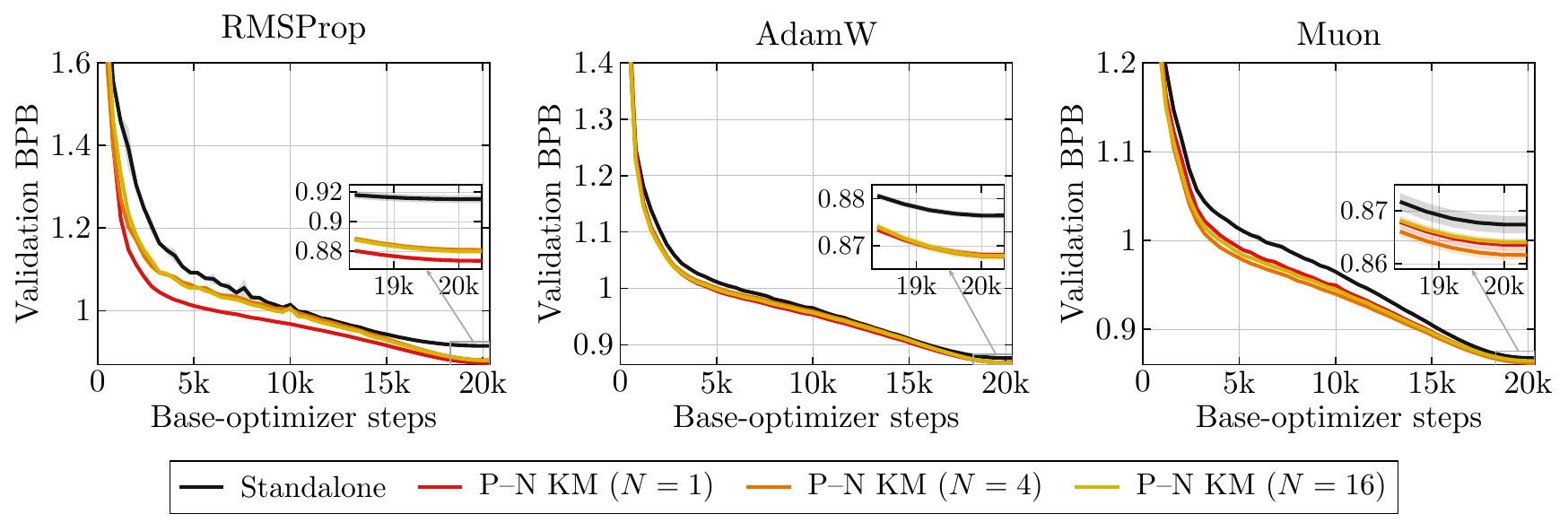}
    \caption{Validation BPB for standalone RMSProp, AdamW, and Muon and separately selected P--N KM configurations at $N\in\{1,4,16\}$. }
    \label{fig:exp5-k-validation-bpb}
\end{figure}

\paragraph{Performance improvement.}
We independently tune the M2 parameters for $N\in\{1,4,16\}$ to determine if the double loop can improve convergence. Table~\ref{tab:exp1-k-final-losses} reports the final validation BPB, and Figure~\ref{fig:exp5-k-validation-bpb} plots the corresponding trajectories alongside the standalone inner optimizers. While every $N$ improves on the standalone baselines, the optimal setting depends on the inner optimizer: RMSProp performs best at $N=1$, Muon achieves its lowest validation BPB at $N=4$, and AdamW remains flat across all three values.

\begin{table}[H]
    \centering
    \setlength{\abovecaptionskip}{0pt}
    \setlength{\belowcaptionskip}{6pt}
    \fontsize{9.5}{11.5}\selectfont
    \setlength{\tabcolsep}{1pt}
    \renewcommand{\arraystretch}{1.05}
    \caption{Final metrics for separately selected $N$-specific P--N KM parameters at $N\in\{1,4,16\}$. Values are three-seed means and sample standard deviations.}
    \label{tab:exp1-k-final-losses}
    \begin{tabular*}{\linewidth}{@{\extracolsep{\fill}}lccccc@{\hspace{4pt}}cc@{\hspace{4pt}}cc@{\hspace{4pt}}cc@{\hspace{4pt}}cc@{}}
        \toprule
        \multirow{2}{*}{Optimizer} & \multirow{2}{*}{$N$} & \multirow{2}{*}{$\lambda$} & \multirow{2}{*}{$\omega$} & \multirow{2}{*}{$\nu$} & \multirow{2}{*}{$\mu$} & \multicolumn{2}{c}{Train loss} & \multicolumn{2}{c}{Train BPB} & \multicolumn{2}{c}{Val loss} & \multicolumn{2}{c}{Val BPB} \\
        \cmidrule(lr){7-8}\cmidrule(lr){9-10}\cmidrule(lr){11-12}\cmidrule(lr){13-14}
         &  &  &  &  & &  Mean & SD & Mean & SD & Mean & SD & Mean & SD \\
        \midrule
    \cosinetablerows{tables/exp1_doubleloop_reparam_rows.tex}
        \bottomrule
    \end{tabular*}
\end{table}

\paragraph{Sensitivity.}
To test sensitivity, we freeze the outer parameters at their optimal single-loop values $(\lambda^*,\omega^*,\nu^*,\mu^*)$ from Table~\ref{tab:exp1-final-losses}, and evaluate for $N\in\{1,2,4,8,16\}$. As shown in Table~\ref{tab:exp1-k-sensitivity}, RMSProp is highly sensitive, achieving its lowest mean validation BPB strictly at $N=1$. In contrast, AdamW and Muon tolerate small increases in $N$: their validation BPB remains flat across $N\in\{1,2,4\}$, reaching the lowest mean at $N=2$. At $N=16$, however, the transferred parameters underperform the standalone baselines for all three optimizers ($0.941$ vs.\ $0.915$, $0.888$ vs.\ $0.876$, and $0.869$ vs.\ $0.867$), indicating that outer parameters must be retuned for large $N$ (as done in Table~\ref{tab:exp1-k-final-losses}).

\begin{table}[H]
    \centering
    \setlength{\abovecaptionskip}{0pt}
    \setlength{\belowcaptionskip}{6pt}
    \fontsize{9.5}{11.5}\selectfont
    \setlength{\tabcolsep}{1pt}
    \renewcommand{\arraystretch}{1.05}
    \caption{Final validation BPB across $N\in\{1,2,4,8,16\}$ at fixed parameters tuned for $N=1$. Values are means and sample standard deviations over three initialization seeds.}
    \label{tab:exp1-k-sensitivity}
    \begin{tabular*}{\linewidth}{@{\extracolsep{\fill}}lcccc@{\hspace{4pt}}cc@{\hspace{4pt}}cc@{\hspace{4pt}}cc@{\hspace{4pt}}cc@{\hspace{4pt}}cc@{}}
        \toprule
        \multirow{2}{*}{Inner optimizer} & \multirow{2}{*}{$\lambda^*$} & \multirow{2}{*}{$\omega^*$} & \multirow{2}{*}{$\nu^*$} & \multirow{2}{*}{$\mu^*$} & \multicolumn{2}{c}{$N=1$} & \multicolumn{2}{c}{$N=2$} & \multicolumn{2}{c}{$N=4$} & \multicolumn{2}{c}{$N=8$} & \multicolumn{2}{c}{$N=16$} \\
        \cmidrule(lr){6-7}\cmidrule(lr){8-9}\cmidrule(lr){10-11}\cmidrule(lr){12-13}\cmidrule(lr){14-15}
         &  &  &  & &  Mean & SD & Mean & SD & Mean & SD & Mean & SD & Mean & SD \\
        \midrule
        \cosinetablerows{tables/exp3_k_reparam_rows.tex}
        \bottomrule
    \end{tabular*}
\end{table}

\subsection{Near-optimal softplus scheduling across training horizons}
\label{sec:exp-schedule}

We explore whether applying time-varying schedules~\citep{yang2026stochastic} to the outer M2 parameters further improves performance. Here we focus on the theoretically near-optimal softplus schedules introduced in Section~\ref{sec:M2-schedule}. Using AdamW as the inner optimizer, we set the base parameters $(\lambda_{\mathrm{base}},\omega_{\mathrm{base}},\nu_{\mathrm{base}})$ for each $N\in\{1,4,16\}$ to the optimally tuned constant parameters from Section~\ref{subsec:exp5-single-double} (Table~\ref{tab:exp1-k-final-losses}). Across training budgets of
$M \in \{1,2,4,8\} \times 20{,}352$
inner-optimizer steps, we compare holding these base parameters fixed (constant schedule) against the practical softplus schedules built around them (described in Section~\ref{sec:M2-schedule}).

\begin{figure}[H]
    \centering
    \includegraphics[width=\textwidth]{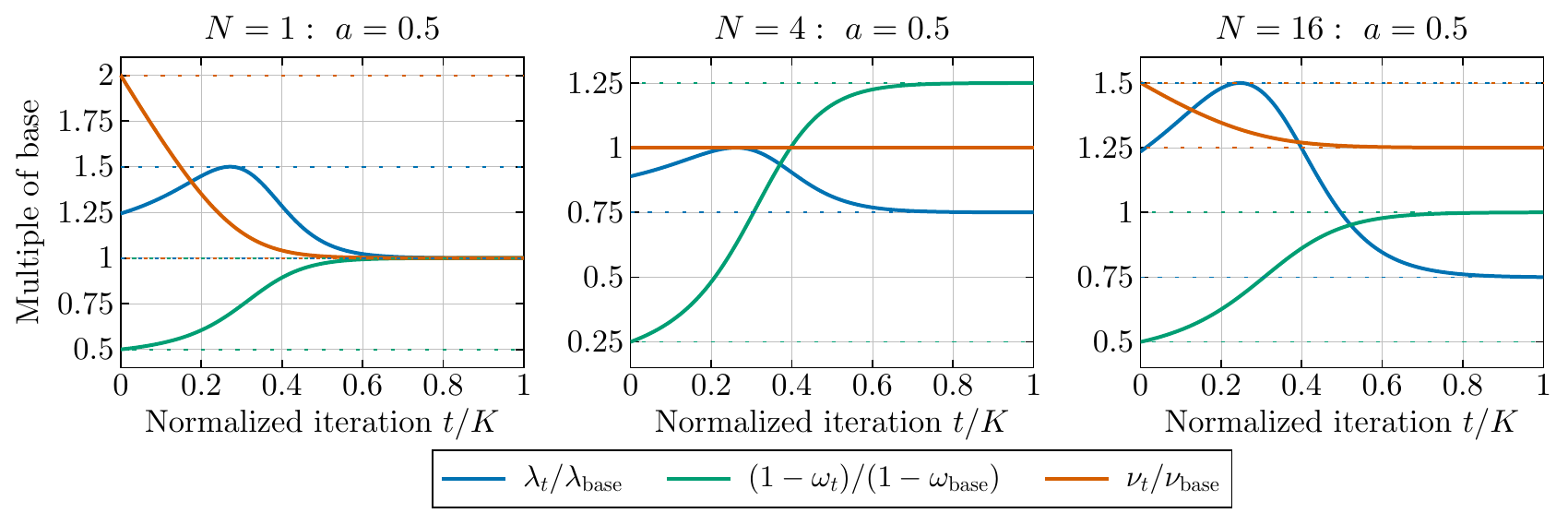}
    \caption{Adapted softplus multipliers ($\lambda_t/\lambda_{\mathrm{base}}$, $(1-\omega_t)/(1-\omega_{\mathrm{base}})$, and $\nu_t/\nu_{\mathrm{base}}$) used at the $1\times$ horizon ($20{,}352$ inner-optimizer steps) for $N\in\{1,4,16\}$.
    $\nu_t$ is held at its base value for $N=4$.
    }
    \label{fig:exp5-softplus-used}
\end{figure}

For each $N$, we tune $a$ and the multiplier intervals $[\ell_\lambda, h_\lambda]$, $[\ell_{1-\omega}, h_{1-\omega}]$ and $[\ell_\nu, h_\nu]$ once at the $1\times$ horizon. We then reuse these values for longer horizons, and only the underlying theoretical sequence is recomputed for each horizon $K=M/N$ via~\eqref{eq:exact-smooth-ikm-parameters}. Table~\ref{tab:exp5-schedule-settings} reports the base parameters and multiplier intervals at the $1\times$ horizon, and Figure~\ref{fig:exp5-softplus-used} shows the resulting schedules.

\begin{table}[H]
    \centering
    \setlength{\abovecaptionskip}{0pt}
    \setlength{\belowcaptionskip}{6pt}
    \fontsize{9.5}{11.5}\selectfont
    \setlength{\tabcolsep}{1pt}
    \renewcommand{\arraystretch}{1.05}
    \caption{M2 parameter adaptation: the base constant schedules are from the tuned parameters of Table~\ref{tab:exp1-k-final-losses}. The softplus schedule uses the listed shape and multiplier ranges at each~$N$.}
    \label{tab:exp5-schedule-settings}
    \begin{tabular*}{\linewidth}{@{\extracolsep{\fill}}ccccccccc@{}}
        \toprule
        $N$ & $a$ & \multicolumn{4}{c}{Base parameters} & \multicolumn{3}{c}{Softplus control multiplier ranges} \\
        \cmidrule(lr){3-6}\cmidrule(lr){7-9}
         &  & $\lambda_{\mathrm{base}}$ & $\omega_{\mathrm{base}}$ & $\nu_{\mathrm{base}}$ & $\mu_{\mathrm{base}}$ & $[\ell_\lambda, h_\lambda]$ & $[\ell_{1-\omega}, h_{1-\omega}]$ & $[\ell_\nu, h_\nu]$ \\
        \midrule
    \cosinetablerows{tables/exp5_schedule_settings_rows.tex}
        \bottomrule
    \end{tabular*}
\end{table}

\begin{figure}[H]
    \centering
    \includegraphics[width=\textwidth]{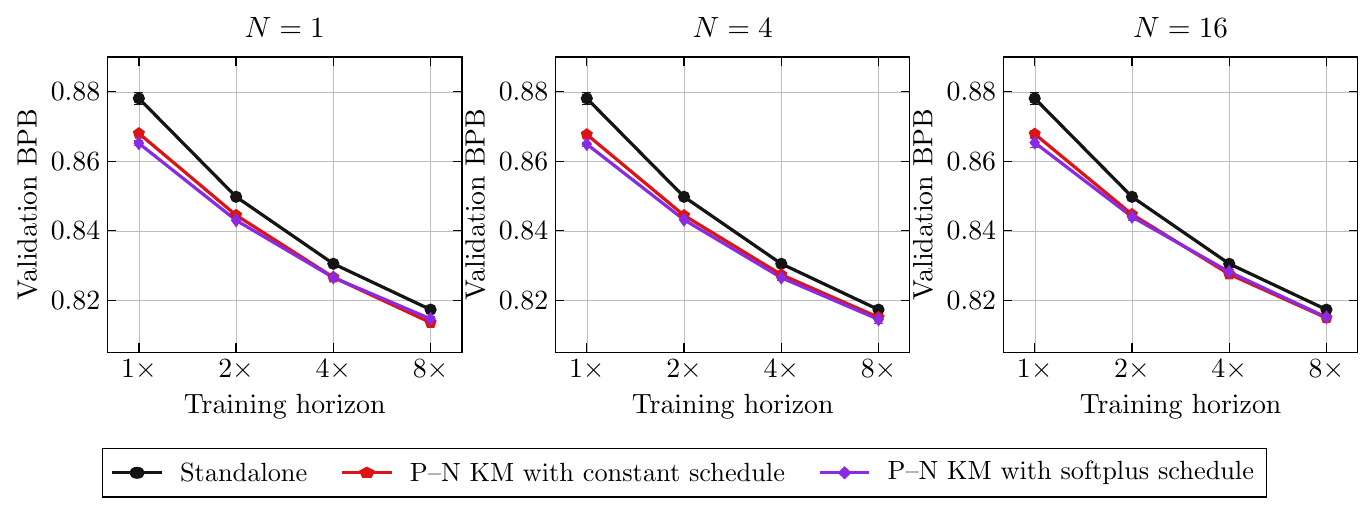}
    \caption{Final validation BPB versus training horizon for $N\in\{1,4,16\}$. Points show three-seed means and error bars show one sample standard deviation. }
    \label{fig:exp5-schedule-endpoints}
\end{figure}

\begin{figure}[H]
    \centering
    \includegraphics[width=\textwidth]{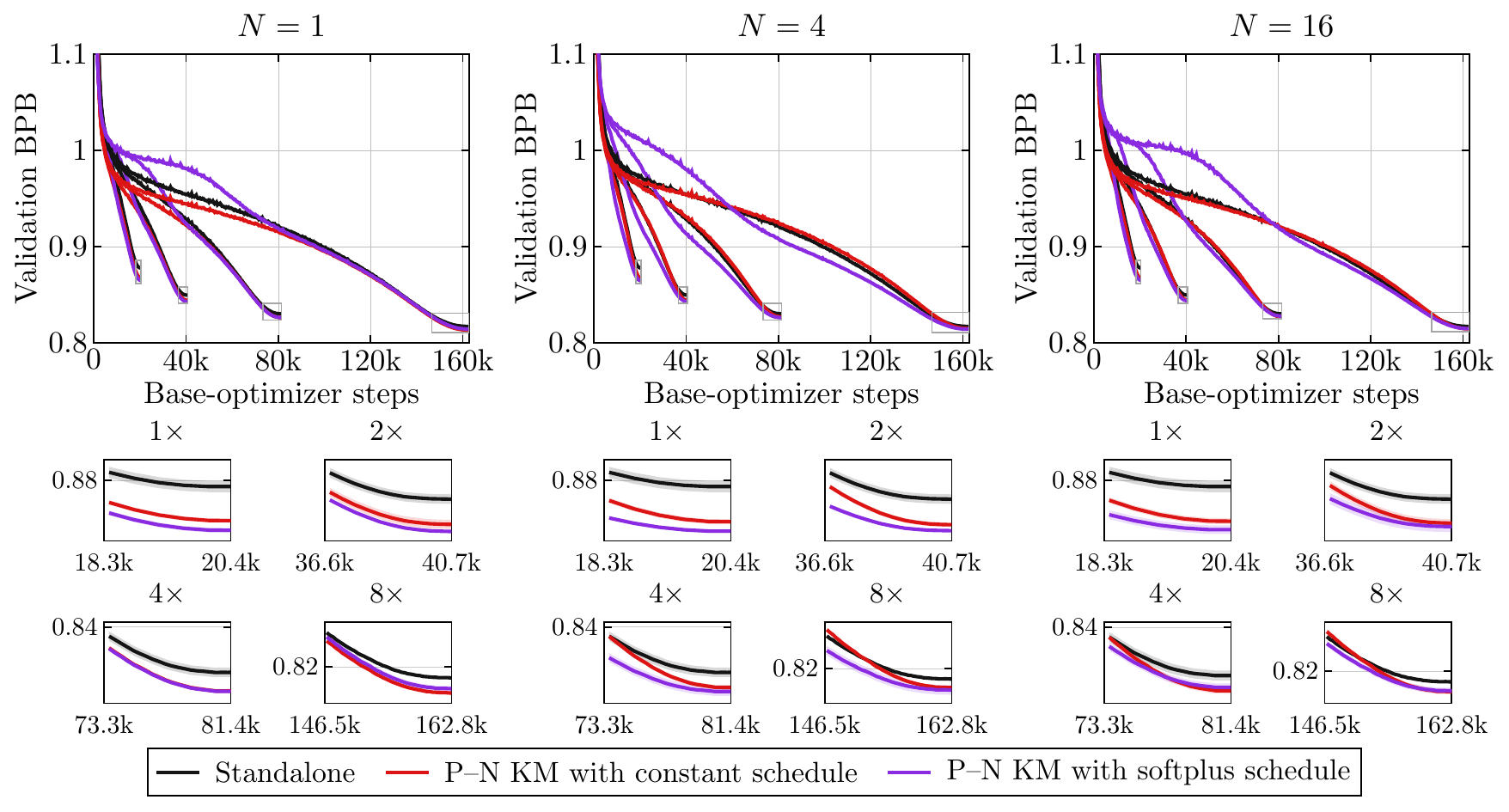}
    \caption{Validation BPB during training with AdamW as the inner optimizer for $N\in\{1,4,16\}$. Curves show three-seed means and bands show one sample standard deviation.}
    \label{fig:exp5-schedule-curves}
\end{figure}

\begin{figure}[H]
    \centering
    \includegraphics[width=\textwidth]{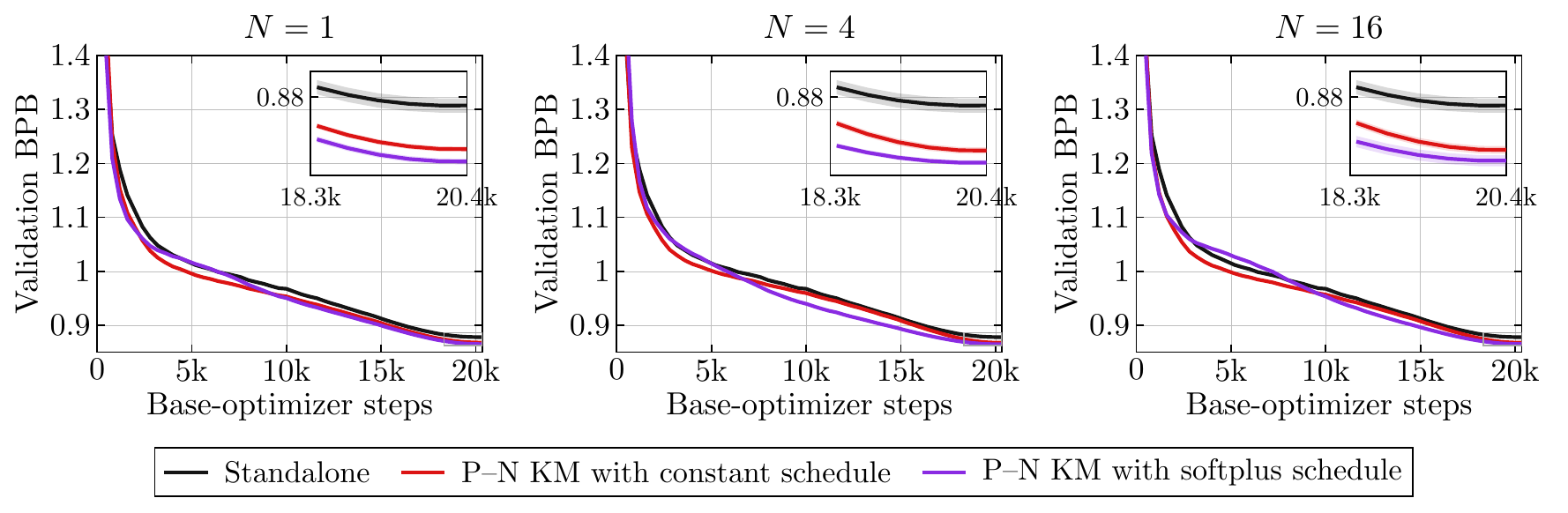}
    \caption{Validation BPB during training at the $1\times$ horizon ($20{,}352$ base-optimizer steps) with AdamW as the inner optimizer for $N\in\{1,4,16\}$. Insets enlarge the last $10\%$ of training. Curves show three-seed means and bands show one sample standard deviation.}
    \label{fig:exp5-schedule-curves-1x}
\end{figure}

Figure~\ref{fig:exp5-schedule-endpoints} reports the final validation BPB and Figure~\ref{fig:exp5-schedule-curves} shows the BPB trajectories across the $\{1,2,4,8\}\times$ horizons; Figure~\ref{fig:exp5-schedule-curves-1x} details the $1\times$ trajectories. At the $1\times$ horizon, the softplus schedule improves on the constant schedule for every $N$ by $0.0025$--$0.0029$ BPB. This gap narrows as the horizon grows, and from $4\times$ onward the two schedules perform comparably (within $0.0015$ BPB). In the $1\times$ trajectories, the softplus curves separate from the constant ones in the second half of training (after steps 6{,}800--9{,}600) and remain lower through the end.

\section{Conclusion}
\label{sec:conclusion}

We present a unified fixed-point framework based on the inertial Krasnosel'ski\u{\i}--Mann (iKM) iteration to understand and design momentum-based optimizers. This perspective demystifies complex single- and double-loop deep learning optimizers like GPA and DiLoCo, showing that they are special cases of the iKM update. Building on the general iKM iteration, we derive the momentum-of-momentum (M2) optimizer. In large language model training, M2 consistently outperforms standalone inner optimizers (RMSProp, AdamW, and Muon) as well as their specialized momentum variants. Finally, we investigate an iteration-dependent parameter schedule for M2, showing that it further improves upon the best-tuned constant parameters.

Scheduling M2 parameters remains a promising direction for future research. Our time-varying schedule---adapted directly from the theoretical softplus schedule~\citep{yang2026stochastic}---already outperforms or matches constant schedules across extended training horizons. However, this approach has three key limitations. First, the underlying softplus schedule relies on a nonexpansive assumption that can be overly pessimistic for neural network landscapes.
Second, the practical schedule requires jointly tuning the shape parameter $a$ and all six multiplier bounds; simpler tuning strategies would be highly desirable. Third, the current schedule is agnostic to model, data and training dynamics. Future work could adapt the M2 schedule to online statistics such as the signal-to-noise ratio as training transitions from an early signal-dominated phase to a late noise-dominated regime to achieve further improvement.

\bibliographystyle{abbrvnat-keepcase}
\bibliography{ikm}

\appendix

\section{QHM and Polyak--Nesterov KM}
\label{app:qhm-pnkm}
To show the equivalence between QHM~\eqref{eqn:qhm-normalized} and Polyak--Nesterov KM~\eqref{eqn:general-ikm}, we write both algorithms in a common form and compare their coefficients. For QHM, using its momentum recurrence, we express the update direction $d_t$ in terms of $m_t$ and $m_{t-1}$ as $d_t = (m_t - \beta_t m_{t-1})/(1-\beta_t)$. The QHM iterate update therefore becomes
\begin{equation}\label{eqn:app-qhm-qhm-expanded}
\begin{aligned}
m_{t}& = \beta_t m_{t-1} + (1-\beta_t)d_t\\
x_{t+1}
&=x_t-\frac{\alpha_t(1-\beta_t\gamma_t)}{1-\beta_t}m_{t}
 +\frac{\alpha_t\beta_t(1-\gamma_t)}{1-\beta_t}m_{t-1}.
 \end{aligned}
\end{equation}

On the other hand, for Polyak--Nesterov KM~\eqref{eqn:general-ikm}, we also construct a momentum buffer $M_t$. Define $M_t := z_t - z_{t+1}$ to be the ``update direction'' in $x_{t+1}=z_{t+1} + \nu_{t+1}(z_{t+1} - z_{t})$. Choose the fixed-point operator as $T_t(x_t) = x_t - \alpha_t d_t$. Together with the Polyak--Nesterov KM update rule~\eqref{eqn:general-ikm}, we derive the following recursion for $M_t$:
\begin{align*}
M_{t} &= z_t - z_{t+1} = z_t - \left((1-\lambda_t) y_t + \lambda_t T_t (x_t)\right) \\
&= z_t - (1-\lambda_t)\left(z_t+\mu_t(z_t-z_{t-1})\right) - \lambda_t \left(z_t+\nu_t(z_t-z_{t-1})\right) + \alpha_t \lambda_t d_t\\
&= \left( (1-\lambda_t)\mu_t + \lambda_t \nu_t \right)M_{t-1} + \alpha_t \lambda_t d_t.
\end{align*}
With the momentum definition, we can also rewrite $x_{t+1}$ in terms of $x_t, M_t, M_{t-1}$ of the form~\eqref{eqn:app-qhm-qhm-expanded}:
\begin{align*}
x_{t+1}
&= z_{t+1} + \nu_{t+1} (z_{t+1} - z_t) \\
&= x_{t} - M_t - \nu_t (z_t-z_{t-1})+ \nu_{t+1} (z_{t+1} - z_t) \\
&= x_t - (1 + \nu_{t+1}) M_{t} +  \nu_t M_{t-1}.
\end{align*}
Combining the two observations above, we obtain the following update rule:
\begin{equation}\label{eqn:app-qhm-ikm-expanded}
    \begin{aligned}
        M_{t} &= \left( (1-\lambda_t)\mu_t + \lambda_t \nu_t \right)M_{t-1} + \alpha_t \lambda_t d_t,\\
        x_{t+1} &= x_t - (1 + \nu_{t+1}) M_{t} +  \nu_t M_{t-1}.
    \end{aligned}
\end{equation}

Note that the sequences generated by~\eqref{eqn:app-qhm-qhm-expanded} and~\eqref{eqn:app-qhm-ikm-expanded} agree if there exists some scalar $c_t$ such that $M_t = c_t m_t$ and the corresponding coefficients match. We first derive the relationships the parameters must satisfy in order for the sequences to agree:
\begin{align*}
&d_t \text{ in momentum:} &&c_t(1-\beta_t)=\lambda_t\alpha_t,\\
&m_{t-1} \text{ in momentum:}&&c_t\beta_t=((1-\lambda_t)\mu_t + \lambda_t \nu_t)c_{t-1},\\
&m_t \text{ in update:}&& (1+\nu_{t+1})c_t=\frac{\alpha_t(1-\beta_t\gamma_t)}{1-\beta_t},\\
&m_{t-1}\text{ in update:}&& \nu_tc_{t-1}=\frac{\alpha_t\beta_t(1-\gamma_t)}{1-\beta_t}.
\end{align*}
Solving these four equations gives us:
\begin{equation*}
\begin{aligned}
c_t &= \frac{\lambda_t \alpha_t}{1-\beta_t}\\
\lambda_t
&=1-\beta_t\gamma_t - \frac{\alpha_{t+1}(1-\beta_t)\beta_{t+1}(1-\gamma_{t+1})}{\alpha_t(1-\beta_{t+1})}, \\
\mu_t &=\frac{\alpha_t\beta_t(1-\beta_{t-1})\gamma_t\lambda_t}{\alpha_{t-1}(1-\beta_t)\lambda_{t-1}(1-\lambda_t)}, \\
\nu_t &=\frac{\alpha_t\beta_t(1-\beta_{t-1})(1-\gamma_t)}{\alpha_{t-1}(1-\beta_t)\lambda_{t-1}}.
\end{aligned}
\end{equation*}

\section{GPA and Polyak--Nesterov KM}
\label{app:gpa-pnkm}
We adopt the same approach as in Appendix~\ref{app:qhm-pnkm} to establish the equivalence between GPA~\eqref{eqn:gpa} and the Polyak--Nesterov KM iteration~\eqref{eqn:general-ikm}. First, we rewrite both algorithms into a common form. Then we compare the coefficients to determine the correspondence between the parameters.

For GPA, we start with expressing $w_t$ in terms of $z_t$ and $z_{t-1}$ as follows:
\begin{equation}\label{eqn:app-gpa_w}
    w_t = \frac{1}{1-\beta_{t-1}} (z_t - \beta_{t-1} z_{t-1}) = z_t + \frac{\beta_{t-1}}{1-\beta_{t-1}} (z_t - z_{t-1}).
\end{equation}
Substituting the above expression of $w_t$ into the $x_t$ update of~\eqref{eqn:gpa} yields
\begin{equation}\label{eqn:app-gpa_x}
    x_t = \gamma_t z_t + (1-\gamma_t) \left(z_t + \frac{\beta_{t-1}}{1-\beta_{t-1}} (z_t - z_{t-1})\right) = z_t + \frac{\beta_{t-1}(1-\gamma_t)}{1-\beta_{t-1}} (z_t - z_{t-1}).
\end{equation}
Next, substituting the $w_{t+1}$ definition, equations~\eqref{eqn:app-gpa_w} and~\eqref{eqn:app-gpa_x} into the $z_{t+1}$ update in~\eqref{eqn:gpa}:
\begin{equation}
\begin{aligned}
    z_{t+1} &= \beta_t z_t + (1-\beta_{t})(w_t - \alpha_t d_t)\\
    &= \beta_t z_t + (1-\beta_{t})z_t + \frac{\beta_{t-1}(1-\beta_{t})}{1-\beta_{t-1}} (z_t - z_{t-1}) - \alpha_t (1-\beta_{t}) d_t\\
    &= z_t + \frac{\beta_{t-1}(1-\beta_{t})}{1-\beta_{t-1}} (z_t - z_{t-1}) - \alpha_t (1-\beta_{t}) d_t.
\end{aligned}
\end{equation}
Together, the GPA update becomes:
\begin{equation}\label{eqn:app-gpa-common}
\begin{aligned}
    x_t &= z_t + \frac{\beta_{t-1}(1-\gamma_t)}{1-\beta_{t-1}} (z_t - z_{t-1}),\\
    z_{t+1} &= z_t + \frac{\beta_{t-1}(1-\beta_{t})}{1-\beta_{t-1}} (z_t - z_{t-1}) - \alpha_t (1-\beta_{t}) d_t.
\end{aligned}
\end{equation}

On the other hand, the Polyak--Nesterov KM admits the exact same form. Define $T_t(x_t):= x_t - \alpha_t d_t$. Substituting the definition for $T_t$, the update rules for $x_t$ and $y_t$ into $z_{t+1}$, we get
\begin{align*}
z_{t+1}&= (1-\lambda_t) (z_t + \mu_t (z_t - z_{t-1})) + \lambda_t (x_t - \alpha_t d_t)\\
&= (1-\lambda_t) (z_t + \mu_t (z_t - z_{t-1})) + \lambda_t (z_t + \nu_t (z_t - z_{t-1}) - \alpha_t d_t)\\
&= z_t + ((1-\lambda_t) \mu_t + \lambda_t \nu_t) (z_t - z_{t-1}) - \lambda_t \alpha_t d_t.
\end{align*}
Combining with the $x_t$ update, we derive:
\begin{equation}\label{eqn:app-pnkm-common}
\begin{aligned}
    x_{t} &= z_t + \nu_t (z_t - z_{t-1}),\\
    z_{t+1} &= z_t + ((1-\lambda_t) \mu_t + \lambda_t \nu_t) (z_t - z_{t-1}) - \lambda_t \alpha_t d_t.
\end{aligned}
\end{equation}

For the sequences in~\eqref{eqn:app-gpa-common} to agree with those in~\eqref{eqn:app-pnkm-common}, it suffices to have matching coefficients for each term hence satisfy the following relationships:
\begin{align*}
    &z_t - z_{t-1}\text{ in } x_t\text{:}&& \nu_t = \frac{\beta_{t-1}(1-\gamma_t)}{1-\beta_{t-1}},\\
    &z_t - z_{t-1}\text{ in } z_{t+1}\text{:}&& (1-\lambda_t) \mu_t + \lambda_t \nu_t = \frac{\beta_{t-1}(1-\beta_t)}{1-\beta_{t-1}},\\
    &d_t \text{ in } z_{t+1}\text{:}&& \lambda_t \alpha_t = \alpha_t (1-\beta_t).
\end{align*}
Solving these three equations gives:
\[
\lambda_t=1-\beta_t, \qquad
\mu_t=\frac{\beta_{t-1}(1-\beta_t)\gamma_t}{(1-\beta_{t-1})\beta_t}, \qquad
\nu_t=\frac{\beta_{t-1}(1-\gamma_t)}{1-\beta_{t-1}}.
\]

\section{EMA-Nesterov and Reflected KM}
\label{app:ema-nesterov-pnkm}
We adopt the same approach as in Appendix~\ref{app:qhm-pnkm} to establish the equivalence between EMA-Nesterov~\eqref{eqn:ema-nesterov} and the reflected KM iteration~\eqref{eqn:general-ikm} with $\mu_t=0$. We first reformulate both algorithms to a common form, then compare corresponding coefficients to derive their parameter relations.

For EMA-Nesterov, we eliminate $w$ from the update rules. Using the definition $T_t(x_t)=\texttt{InnerOptimizer}(x_t, N_t)$ in $w_{t+1}$ gives:
\[
w_{t+1} = T_t(x_t).
\]
Then we express $w_{t}$ using $x$ and $m$ following the construction of $x_t$:
\[
w_{t} = x_t - \kappa_{t}m_{t}.
\]
Together, the momentum buffer $m_{t+1}$ can be rewritten as:
\[
m_{t+1} = \beta_{t} m_{t} + (1-\beta_{t}) (T_t(x_t) - x_t + \kappa_{t}m_{t})
= (\kappa_{t} + \beta_{t} - \kappa_{t} \beta_t) m_{t} + (1-\beta_{t})(T_t(x_t)- x_t).
\]
Again substituting the $T_t$ definition into $x_t$, and combining with the momentum expression above yields:
\begin{equation}\label{eqn:app-ema-nesterov-reform}
\begin{aligned}
    m_{t+1} &= (\kappa_{t} + \beta_{t} - \kappa_{t} \beta_t) m_{t} + (1-\beta_{t})(T_t(x_t)- x_t)\\
    x_{t+1} &= T_t(x_t) + \kappa_{t+1} m_{t+1}.
\end{aligned}
\end{equation}

On the other hand, starting from reflected KM iteration~\eqref{eqn:general-ikm} with $\mu_t=0$, we define $M_t:= z_{t} - z_{t-1}$. Then we can rewrite $x_t$, $y_t$, $z_{t+1}$ following the iKM update and $M_t$ definition as follows:
\begin{equation}\label{eqn:app-ema-nesterov-rkm-xz}
    x_t = z_t + \nu_t M_{t}, \qquad y_t = z_t, \qquad z_{t+1} = (1-\lambda_{t}) y_{t} + \lambda_t T_t(x_t) = (1-\lambda_{t}) z_{t} + \lambda_t T_t(x_t).
\end{equation}
Substituting~\eqref{eqn:app-ema-nesterov-rkm-xz} into $M_{t+1}$, we derive the following:
\begin{equation}\label{eqn:app-rkm-m}
    \begin{aligned}
    M_{t+1} = z_{t+1} - z_{t}
    = (1-\lambda_{t}) z_{t} + \lambda_t T_t(x_t) - z_t
    = -\lambda_{t} z_{t} + \lambda_t T_t(x_t)
    = \lambda_t \nu_t M_{t}  + \lambda_t (T_t(x_t) - x_t).
\end{aligned}
\end{equation}
Similarly, substituting~\eqref{eqn:app-ema-nesterov-rkm-xz} into the $x_{t+1}$ update in~\eqref{eqn:general-ikm}, we obtain:
\begin{align*}
x_{t+1} &= z_{t+1} + \nu_{t+1} M_{t+1} = (1-\lambda_{t}) z_{t} + \lambda_t T_t(x_t) + \nu_{t+1} M_{t+1} \\
&= (1-\lambda_{t}) x_{t} - (1-\lambda_{t}) \nu_t M_{t}+ \lambda_t T_t(x_t) + \nu_{t+1} M_{t+1}\\
&= (1-\lambda_{t}) x_{t} - \frac{1-\lambda_{t}}{\lambda_t} M_{t+1} + (1-\lambda_{t}) (T_t(x_t) - x_t) + \lambda_t T_t(x_t) + \nu_{t+1} M_{t+1} \\
&=  T_t(x_t) + \left(\nu_{t+1} - \frac{1-\lambda_{t}}{\lambda_t}\right) M_{t+1},
\end{align*}
where the third equation follows from~\eqref{eqn:app-rkm-m}.
Combining these results, the reflected KM can be rewritten in a form of~\eqref{eqn:app-ema-nesterov-reform}:
\begin{equation}
    \begin{aligned}\label{eqn:app-rkm-reform}
        M_{t+1} &= \lambda_t \nu_t M_{t}  + \lambda_t (T_t(x_t) - x_t),\\
        x_{t+1} &=  T_t(x_t) + \left(\nu_{t+1} - \frac{1-\lambda_{t}}{\lambda_t}\right) M_{t+1}.
    \end{aligned}
\end{equation}

Note that the sequences generated by~\eqref{eqn:app-ema-nesterov-reform} and~\eqref{eqn:app-rkm-reform} agree if there exists some scalar $c_t$ such that $M_t = c_t m_t$ and the corresponding coefficients match. We first list the relations the parameters should satisfy in order for the sequences to agree:
\begin{align*}
&T_t(x_t)-x_t \text{ in momentum:} &&c_{t+1}(1-\beta_t)=\lambda_t,\\
&m_{t} \text{ in momentum:}&&c_{t+1}(\kappa_{t} + \beta_t - \kappa_{t}\beta_t)= c_{t}\lambda_t \nu_t,\\
&m_{t+1}\text{ in $x$ update:}&& \kappa_{t+1} = c_{t+1} \left(\nu_{t+1} - \frac{1-\lambda_t}{\lambda_t}\right).
\end{align*}
Solving these three equations gives us
$c_{t+1} = \frac{1}{1-\beta_t}-\frac{\beta_{t+1}}{1-\beta_{t+1}}$
and
\begin{equation*}
\lambda_t = 1-\frac{\beta_{t+1}(1-\beta_t)}{1-\beta_{t+1}},\qquad
\mu_t = 0, \qquad
\nu_t = \frac{(1-\beta_{t-1})\bigl(\beta_t+(1-\beta_t)\kappa_t\bigr)}{1-2\beta_t+\beta_{t-1}\beta_t}.
\end{equation*}

\section{Derivation of the M2 optimizer}
\label{app:M2-derivation}

We start with the stochastic Polyak--Nesterov KM iteration~\eqref{eqn:general-ikm}.
By shifting the indices in the second equation up by~1, we obtain
\[
x_{t+1} = z_{t+1} + \nu_{t+1} (z_{t+1} - z_t).
\]
Then we substitute the third equation in~\eqref{eqn:general-ikm} into the first $z_{t+1}$ above, which gives
\begin{equation}\label{eqn:m2-derivation-1}
x_{t+1} = (1-\lambda_t) y_t + \lambda_t T_t(x_t) + \nu_{t+1} (z_{t+1} - z_t).
\end{equation}
Notice that $y_t$ can be expressed by $x_t$, $z_t$, and $z_{t-1}$ in light of the first two equations of~\eqref{eqn:general-ikm}:
\begin{equation}\label{eqn:m2-derivation-2}
y_t = x_t + (\mu_t-\nu_t)(z_t-z_{t-1}).
\end{equation}
Substituting the above expression of $y_t$ into~\eqref{eqn:m2-derivation-1}, we obtain
\begin{align*}
    x_{t+1} &= (1-\lambda_t) (x_t + (\mu_t-\nu_t)(z_t-z_{t-1})) + \lambda_t T_t(x_t) + \nu_{t+1} (z_{t+1} - z_t)\\
    &= x_t - \lambda_t (x_t - T_t(x_t)) + (1-\lambda_t) (\mu_t-\nu_t)(z_{t}-z_{t-1}) + \nu_{t+1} (z_{t+1} - z_{t}).
\end{align*}
To capture the recurrent terms $(z_{t} - z_{t-1})$ and $(z_{t+1} - z_{t})$ above, we define the momentum
\[
m_t:=- (z_{t+1} - z_{t}),
\]
which allows us to rewrite $x_{t+1}$ in a more compact way:
\begin{equation}\label{eqn:compact-z-m}
x_{t+1} = x_t - (1-\lambda_t) (\mu_t-\nu_t)m_{t-1} - \nu_{t+1} m_{t} - \lambda_t \bigl(x_t - T_t(x_t)\bigr).
\end{equation}

Next, we derive a recurrent equation for~$m_t$. Using the third equation in~\eqref{eqn:general-ikm} for $z_{t+1}$, we have
\[
m_t = z_t-z_{t+1} = z_t - (1-\lambda_t) y_t - \lambda_t T_t(x_t).
\]
Again, we invoke the expression of $y_t$ in~\eqref{eqn:m2-derivation-2} to obtain
\begin{align}
    m_t &= z_t - (1-\lambda_t) (x_t + (\mu_t-\nu_t)(z_t-z_{t-1})) - \lambda_t T_t(x_t) \nonumber \\
    &= (z_t-x_t) - (1-\lambda_t)(\mu_t-\nu_t)(z_t-z_{t-1}) + \lambda_t \bigl(x_t - T_t(x_t)\bigr).
    \label{eqn:mom-recurring}
\end{align}
The first term above, $z_t-x_t$, is related to $z_t - z_{t-1}$ using the second equation of~\eqref{eqn:general-ikm} as:
\[
z_t-x_t = - \nu_t (z_t-z_{t-1}) = \nu_t m_{t-1}.
\]
Substituting the above equation and $z_t-z_{t-1}=-m_{t-1}$ into~\eqref{eqn:mom-recurring} yields:
\begin{align*}
    m_t &= \nu_t m_{t-1}  + (1-\lambda_t)(\mu_t-\nu_t)m_{t-1} + \lambda_t\bigl(x_t - T_t(x_t)\bigr)\\
    &=\bigl( (1-\lambda_t)\mu_t + \lambda_t\nu_t \bigr) m_{t-1} + \lambda_t \bigl(x_t -  T_t(x_t)\bigr).
\end{align*}
Using the above equation to eliminate the term $\lambda_t(x_t-T_t(x_t))$ in~\eqref{eqn:compact-z-m}, we get
\begin{align*}
    x_{t+1}&= x_t - \left(m_t + \nu_{t+1} m_{t} - \nu_t m_{t-1} \right).
\end{align*}

In summary, we derived the following algorithm from the Polyak--Nesterov KM iteration:
\[
\begin{aligned}
    m_t &= \bigl((1-\lambda_t)\mu_t + \lambda_t\nu_t\bigr) m_{t-1} + \lambda_t \bigl(x_t -  T_t(x_t)\bigr) \\
    x_{t+1}&= x_t - (m_t + \nu_{t+1}m_t  - \nu_t m_{t-1} ),
\end{aligned}
\]
which is exactly the M2 optimizer~\eqref{eqn:full-m2} with the substitution $\Delta_t=x_t-T(x_t)$.

\section{Softplus schedules for two additional horizons}
\label{app:softplus}
\begin{figure}[!t]
    \centering
    \includegraphics[width=0.9\textwidth]{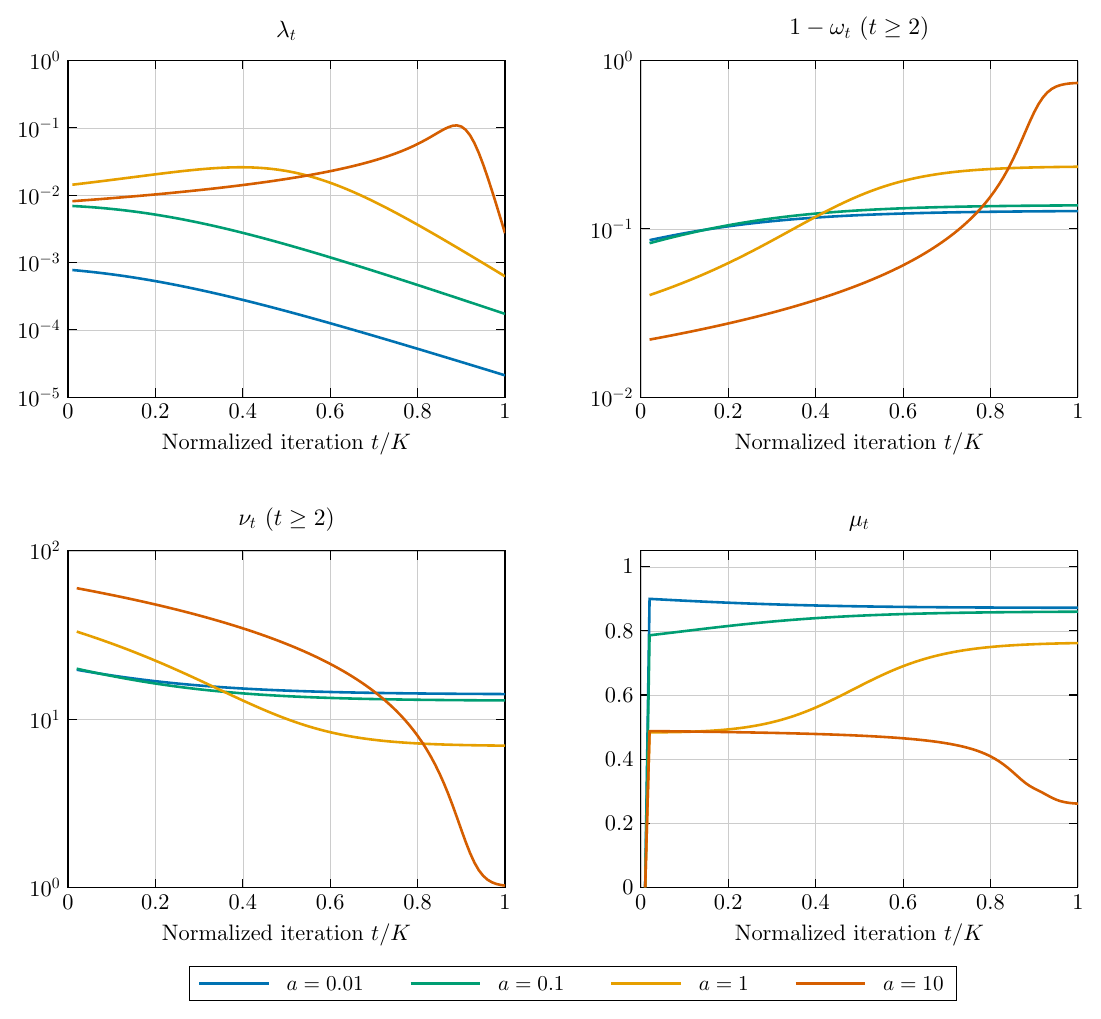}
    \caption{Optimal schedules for the iKM parameters $(\lambda_t, \mu_t,\nu_t)$ and $1-\omega_t$ over the iteration horizon $K=10^2$,
    with the hyperparameter $a\in\{0.01,0.1,1,10\}$.}
    \label{fig:stochastic-ikm-softplus-K100}
\end{figure}

\begin{figure}[!t]
    \centering
    \includegraphics[width=0.9\textwidth]{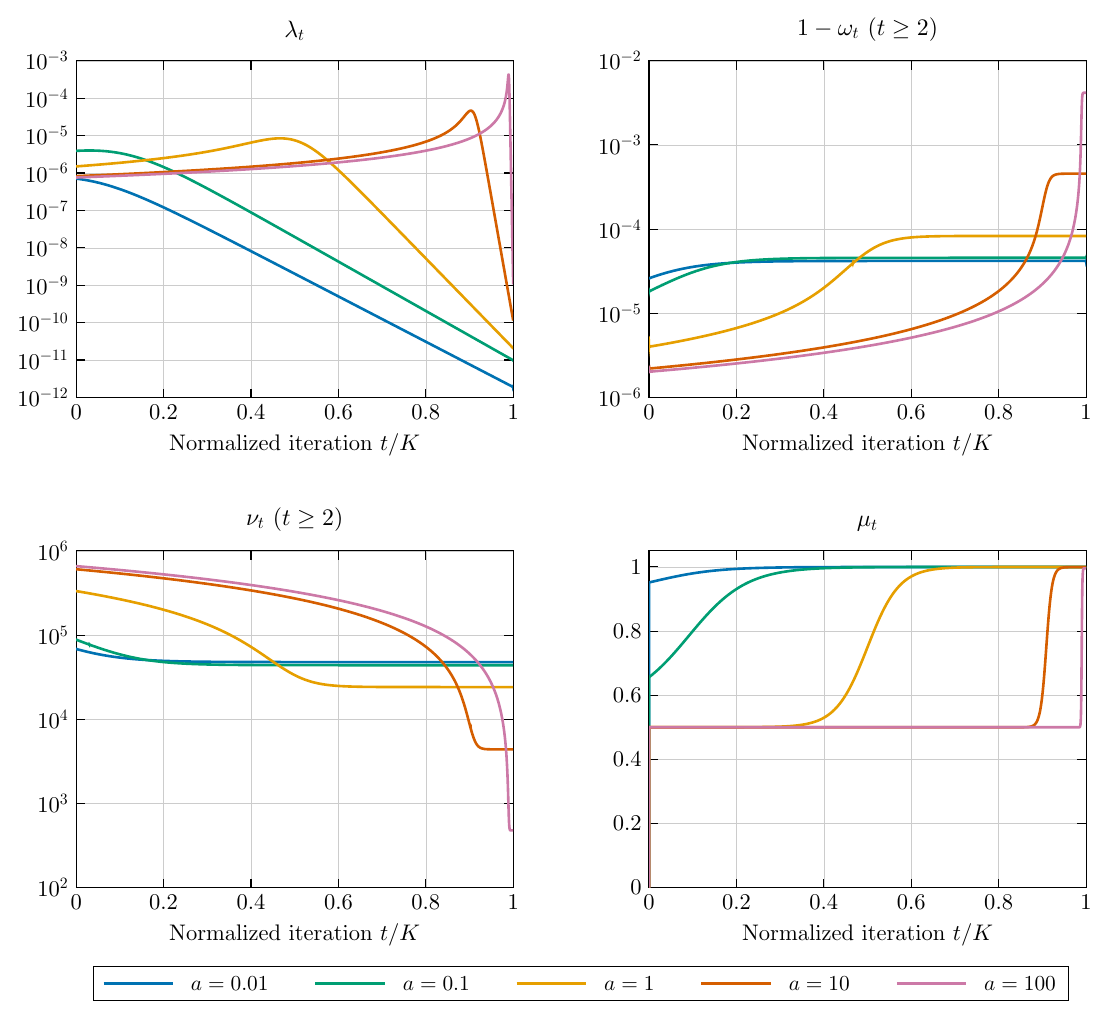}
    \caption{Optimal schedules for the iKM parameters $(\lambda_t, \mu_t,\nu_t)$ and $1-\omega_t$ over the iteration horizon $K=10^6$,
    with the hyperparameter $a\in\{0.01,0.1,1,10,100\}$.}
    \label{fig:stochastic-ikm-softplus-K1e6}
\end{figure}

Figures~\ref{fig:stochastic-ikm-softplus-K100} and~\ref{fig:stochastic-ikm-softplus-K1e6}
show the optimal schedules for the iKM parameters $(\lambda_t,\mu_t,\nu_t)$ and the corresponding $\omega_t=(1-\lambda_t)\mu_t+\lambda_t\nu_t$ for the horizons $K=10^2$ and $K=10^6$ respectively.
For $K=10^2$ the admissible range is $a\leq K\log2/\log K-1\approx14.05$, so
$a=100$ is omitted.

\clearpage

\section{Polyak--Nesterov KM parameter sensitivity}
\label{app:exp3-sensitivity}

Figure~\ref{fig:exp3-sensitivity-mu} summarizes final validation BPB at $\lambda + \omega=1$ and $N=1$. The tables below give the corresponding three-seed means and sample standard deviations in the M2 parameters. The grid is fully populated with 16 cells for each of RMSProp, AdamW, and Muon. Every cell uses three distinct initialization seeds.

\begin{table}[H]
    \centering
    \setlength{\abovecaptionskip}{0pt}
    \setlength{\belowcaptionskip}{6pt}
    \fontsize{8.5}{10.5}\selectfont
    \renewcommand{\arraystretch}{0.95}
    \setlength{\tabcolsep}{0.5pt}
    \caption{Validation BPB at the final step 20{,}352 over the M2 parameters $(\omega,\nu)$ and the corresponding iKM parameter $\mu$ at $\lambda+\omega=1$ and $N=1$. Values are means and sample standard deviations over three initialization seeds. Bold marks the lowest unrounded mean per optimizer; $\dagger$ marks means $\geq1$.}
    \label{tab:exp3-sensitivity}
    \begin{tabular*}{\linewidth}{@{\extracolsep{\fill}}ccccc@{\hspace{8pt}}ccccc@{\hspace{8pt}}ccccc@{}}
        \toprule
        \multicolumn{5}{c}{\textbf{RMSProp}} & \multicolumn{5}{c}{\textbf{AdamW}} & \multicolumn{5}{c}{\textbf{Muon}} \\
        \cmidrule(lr){1-5}\cmidrule(lr){6-10}\cmidrule(lr){11-15}
        $\omega$ & $\nu$ & $\mu$ & Mean & SD & $\omega$ & $\nu$ & $\mu$ & Mean & SD & $\omega$ & $\nu$ & $\mu$ & Mean & SD \\
        \midrule
        \cosinetablerows{tables/exp3_momentum_reparam_rows.tex}
        \bottomrule
    \end{tabular*}
\end{table}

\end{document}

%% file: math_commands.tex
\usepackage{amsmath,amsfonts,bm}

\def\1{\bm{1}}
\DeclareMathAlphabet{\mathsfit}{\encodingdefault}{\sfdefault}{m}{sl}
\SetMathAlphabet{\mathsfit}{bold}{\encodingdefault}{\sfdefault}{bx}{n}
\newcommand{\E}{\mathbb{E}}

\newcommand{\R}{\mathbb{R}}

\usepackage{amssymb}

%% file: defs.tex
\DeclareMathOperator*{\Fix}{{Fix}}

\usepackage{xcolor}
\definecolor{mydarkblue}{rgb}{0,0.08,0.45}
\definecolor{mygreen}{rgb}{0.032, 0.6392, 0.2039}
\definecolor{mypurple}{HTML}{B266FF}

%% file: ikm.bib
@inproceedings{kingma2015adam,
  title={Adam: A Method for Stochastic Optimization},
  author={Kingma, Diederik P and Ba, Jimmy},
  booktitle={Proceedings of the International Conference on Learning Representations (ICLR)},
  url={https://arxiv.org/abs/1412.6980},
  year={2015}
}

@misc{rmsprop2012lecture,
  title={Lecture 6.5-rmsprop: Divide the gradient by a running average of its recent magnitude},
  author={Tieleman, Tijmen and Hinton, Geoffrey},
  howpublished={COURSERA: Neural Networks for Machine Learning, Vol. 4, No. 2, pp. 26--31},
  year={2012}
}

@misc{liu2020laprop,
      title={{LaProp}: Separating Momentum and Adaptivity in {Adam}},
      author={Liu Ziyin and Zhikang T. Wang and Masahito Ueda},
      year={2021},
      howpublished={arXiv:2002.04839},
      eprint={2002.04839},
      archivePrefix={arXiv},
      primaryClass={cs.LG},
      url={https://arxiv.org/abs/2002.04839}
}

@inproceedings{zhang2019lookahead,
  author = {Zhang, Michael and Lucas, James and Hinton, Geoffrey and Ba, Jimmy},
 booktitle = {Advances in Neural Information Processing Systems},
 editor = {H. Wallach and H. Larochelle and A. Beygelzimer and F. d'Alch\'{e}-Buc and E. Fox and R. Garnett},
 publisher = {Curran Associates, Inc.},
 title = {Lookahead Optimizer: k steps forward, 1 step back},
 url = {https://proceedings.neurips.cc/paper_files/paper/2019/file/90fd4f88f588ae64038134f1eeaa023f-Paper.pdf},
 volume = {32},
 year = {2019}
}

@article{cortild2025km,
  title = {Krasnoselskii–Mann Iterations: Inertia, Perturbations and Approximation},
  volume = {204},
  ISSN = {1573-2878},
  url = {http://dx.doi.org/10.1007/s10957-024-02600-5},
  DOI = {10.1007/s10957-024-02600-5},
  number = {2},
  journal = {Journal of Optimization Theory and Applications},
  publisher = {Springer Science and Business Media LLC},
  author = {Cortild, Daniel and Peypouquet, Juan},
  year = {2025},
  month = {Jan},
  pages = {35}
}

@misc{cortild2026stochastic,
  author = {Daniel Cortild and Coralia Cartis and Juan Peypouquet},
  title = {Stochastic Krasnoselskii--Mann Iterations: Convergence without Uniformly Bounded Variance},
  eprint={2604.22581},
  archivePrefix={arXiv},
  year = {2026},
  primaryclass = {math.OC},
  doi = {10.48550/arXiv.2604.22581},
  url = {https://arxiv.org/abs/2604.22581},
}

@InProceedings{Sutskever2013momentum,
  title = 	 {On the importance of initialization and momentum in deep learning},
  author = 	 {Sutskever, Ilya and Martens, James and Dahl, George and Hinton, Geoffrey},
  booktitle = 	 {Proceedings of the 30th International Conference on Machine Learning},
  pages = 	 {1139--1147},
  year = 	 {2013},
  editor = 	 {Dasgupta, Sanjoy and McAllester, David},
  volume = 	 {28},
  number =       {3},
  series = 	 {Proceedings of Machine Learning Research},
  address = 	 {Atlanta, Georgia, USA},
  month = 	 {17--19 Jun},
  publisher =    {PMLR},
  url = 	 {https://proceedings.mlr.press/v28/sutskever13.html},
}

@inproceedings{ma2019qhm,
title={Quasi-hyperbolic momentum and {Adam} for deep learning},
author={Jerry Ma and Denis Yarats},
booktitle={International Conference on Learning Representations},
year={2019},
url={https://openreview.net/forum?id=S1fUpoR5FQ},
}

@misc{douillard2024diloco,
      title={{DiLoCo}: Distributed Low-Communication Training of Language Models},
      author={Arthur Douillard and Qixuan Feng and Andrei A. Rusu and Rachita Chhaparia and Yani Donchev and Adhiguna Kuncoro and Marc'Aurelio Ranzato and Arthur Szlam and Jiajun Shen},
      year={2024},
      howpublished={arXiv:2311.08105},
      eprint={2311.08105},
      archivePrefix={arXiv},
      primaryClass={cs.LG},
      url={https://arxiv.org/abs/2311.08105},
}

@misc{defazio2025gpa,
      title={Smoothing {DiLoCo} with Primal Averaging for Faster Training of {LLM}s},
      author={Aaron Defazio and Konstantin Mishchenko and Parameswaran Raman and Hao-Jun Michael Shi and Lin Xiao},
      year={2026},
      eprint={2512.17131},
      archivePrefix={arXiv},
      primaryClass={cs.LG},
      url={https://arxiv.org/abs/2512.17131}, 
}

@misc{kallusky2025snoo,
      title={{SNOO}: Step-{K} {Nesterov Outer Optimizer} -- The Surprising Effectiveness of {Nesterov} Momentum Applied to Pseudo-Gradients},
      author={Dominik Kallusky and Vinay Rao and Vishal Nandavanam and Hao-Jun Michael Shi},
      year={2025},
      howpublished={arXiv:2510.15830},
      eprint={2510.15830},
      archivePrefix={arXiv},
      primaryClass={cs.LG},
      url={https://arxiv.org/abs/2510.15830},
}

@article{bravo2024stochastic,
author = {Bravo, Mario and Cominetti, Roberto},
title = {Stochastic Fixed-Point Iterations for Nonexpansive Maps: Convergence and Error Bounds},
journal = {SIAM Journal on Control and Optimization},
volume = {62},
number = {1},
pages = {191-219},
year = {2024},
doi = {10.1137/22M1515550},
URL = {https://doi.org/10.1137/22M1515550},
eprint = {https://doi.org/10.1137/22M1515550}
}

@article{reich1979weakconvergence,
author = {Simeon Reich},
title = {Weak convergence theorems for nonexpansive mappings in Banach spaces},
journal = {Journal of Mathematical Analysis and Applications},
volume = {67},
number = {2},
pages = {274-276},
year = {1979},
issn = {0022-247X},
doi = {10.1016/0022-247X(79)90024-6},
url = {https://doi.org/10.1016/0022-247X(79)90024-6}
}

@article{mann1953mean,
author = {Mann, W. Robert},
title = {Mean value methods in iteration},
journal = {Proceedings of the American Mathematical Society},
volume = {4},
number = {3},
pages = {506--510},
year = {1953},
url  = {https://doi.org/10.2307/2032162}
}

@article{krasnoselskii1955two,
author = {Krasnosel'ski\u\i, M. A.},
title = {Two remarks on the method of successive approximations},
journal = {Uspekhi Matematicheskikh Nauk},
volume = {10},
number = {1},
pages = {123--127},
year = {1955},
url = {http://mi.mathnet.ru/eng/rm7954}
}

@InProceedings{foster2019complexity,
  title = 	 {The Complexity of Making the Gradient Small in Stochastic Convex Optimization},
  author =       {Foster, Dylan J. and Sekhari, Ayush and Shamir, Ohad and Srebro, Nathan and Sridharan, Karthik and Woodworth, Blake},
  booktitle = 	 {Proceedings of the Thirty-Second Conference on Learning Theory},
  pages = 	 {1319--1345},
  year = 	 {2019},
  editor = 	 {Beygelzimer, Alina and Hsu, Daniel},
  volume = 	 {99},
  series = 	 {Proceedings of Machine Learning Research},
  month = 	 {25--28 Jun},
  publisher =    {PMLR},
  url = 	 {https://proceedings.mlr.press/v99/foster19b.html},
}

@book{Nesterov04book,
    author = {Yurii Nesterov},
    title = {Introductory Lectures on Convex Optimization: A Basic Course},
    publisher = {Kluwer Academic Publishers},
    year = {2004}
}

@article{GhadimiLan2012generic,
author = {Ghadimi, Saeed and Lan, Guanghui},
title = {Optimal Stochastic Approximation Algorithms for Strongly Convex Stochastic Composite Optimization I: A Generic Algorithmic Framework},
journal = {SIAM Journal on Optimization},
volume = {22},
number = {4},
pages = {1469-1492},
year = {2012},
doi = {10.1137/110848864},
URL = { 
        https://doi.org/10.1137/110848864
},
eprint = { 
    https://doi.org/10.1137/110848864
}
}

@article{polyak1964some,
title = {Some methods of speeding up the convergence of iteration methods},
journal = {USSR Computational Mathematics and Mathematical Physics},
volume = {4},
number = {5},
pages = {1-17},
year = {1964},
issn = {0041-5553},
doi = {10.1016/0041-5553(64)90137-5},
url = {https://doi.org/10.1016/0041-5553(64)90137-5},
author = {B.T. Polyak},
}

@article{alvarez2001inertial,
  title={An Inertial Proximal Method for Maximal Monotone Operators via Discretization of a Nonlinear Oscillator with Damping},
  author={Alvarez, Felipe and Attouch, Hedy},
  journal={Set-Valued Analysis},
  volume={9},
  number={1},
  pages={3--11},
  year={2001},
  publisher={Springer},
  URL = {https://doi.org/10.1023/A:1011253113155}
}

@article{dong2015accelerated,
  title={Accelerated {Mann} and {CQ} algorithms for finding a fixed point of a nonexpansive mapping},
  author={Dong, Qiao-Li and Yuan, Han-bo},
  journal={Fixed Point Theory and Applications},
  volume={2015},
  number={1},
  pages={125},
  year={2015},
  publisher={Springer},
  url={https://doi.org/10.1186/s13663-015-0374-6},
  doi={10.1186/s13663-015-0374-6}
}

@article{nesterov1983method,
  title={A method for solving the convex programming problem with convergence rate {$O(1/k^2)$}},
  author={Yurii Nesterov},
  journal={Proceedings of the USSR Academy of Sciences},
  year={1983},
  volume={269},
  pages={543--547},
  url={https://api.semanticscholar.org/CorpusID:145918791}
}

@article{mainge2008convergence,
  title={Convergence theorems for inertial KM-type algorithms},
  author={Maing{\'e}, Paul-Emile},
  journal={Journal of Computational and Applied Mathematics},
  volume={219},
  number={1},
  pages={223--236},
  year={2008},
  publisher={Elsevier},
  doi={10.1016/j.cam.2007.07.021},
  url={https://scixplorer.org/link_gateway/2008JCoAM.219..223M/doi:10.1016/j.cam.2007.07.021}
}

@article{moudafi2003convergence,
  title={Convergence of a splitting inertial proximal method for monotone operators},
  author={Moudafi, Abdellatif and Oliny, M},
  journal={Journal of Computational and Applied Mathematics},
  volume={155},
  number={2},
  pages={447--454},
  year={2003},
  publisher={Elsevier}
}

@article{Moudafi2018,
  title = {A Reflected Inertial Krasnoselskii-Type Algorithm for Lipschitz Pseudo-Contractive Mappings},
  volume = {44},
  ISSN = {1735-8515},
  url = {http://dx.doi.org/10.1007/s41980-018-0074-1},
  DOI = {10.1007/s41980-018-0074-1},
  number = {4},
  journal = {Bulletin of the Iranian Mathematical Society},
  publisher = {Springer Science and Business Media LLC},
  author = {Moudafi,  A.},
  year = {2018},
  month = jun,
  pages = {1109–1115}
}

@article{matsushita2017,
title={ON THE CONVERGENCE RATE OF THE KRASNOSEL’SKI\u{I}–MANN ITERATION},
volume={96},
DOI={10.1017/S000497271600109X},
number={1},
journal={Bulletin of the Australian Mathematical Society},
author={Matsushita, Shin-Ya},
year={2017},
pages={162–170},
}

@Incollection{dong2018general,
author="Dong, Qiao-Li
and Cho, Yeol Je
and Rassias, Themistocles M.",
editor="Rassias, Themistocles M.",
title="General Inertial Mann Algorithms and Their Convergence Analysis for Nonexpansive Mappings",
bookTitle="Applications of Nonlinear Analysis",
year="2018",
publisher="Springer International Publishing",
address="Cham",
pages="175--191",
isbn="978-3-319-89815-5",
doi="10.1007/978-3-319-89815-5_7",
url="https://doi.org/10.1007/978-3-319-89815-5_7"
}

@article{dong2021general,
  title={A general inertial projected gradient method for variational inequality problems},
  author={Dong, Qiao-Li and He, Songnian and Liu, Lulu},
  journal={Computational and Applied Mathematics},
  volume={40},
  number={5},
  pages={168},
  year={2021},
  publisher={Springer},
  doi={10.1007/s40314-021-01540-4},
  url={https://doi.org/10.1007/s40314-021-01540-4}
}

@book{dong2022book,
  title={The Krasnosel'ski\u\i-Mann Iterative Method: Recent Progress and Applications},
  author={Dong, Qiao-Li and Cho, Yeol Je and He, Songnian and Pardalos, Panos M and Rassias, Themistocles M},
  year={2022},
  series={SpringerBriefs in Optimization},
  publisher={Springer Cham},
  doi={10.1007/978-3-030-91654-1},
  url={https://doi.org/10.1007/978-3-030-91654-1}
}

@article{boct2023fast,
  title = {Fast {Krasnosel'ski\u{\i}--Mann} Algorithm with a Convergence Rate of the Fixed Point Iteration of \(\boldsymbol{{ o} \left(\frac{1}{{ k}} \right)}\)},
  volume = {61},
  ISSN = {1095-7170},
  url = {http://dx.doi.org/10.1137/22M1504305},
  DOI = {10.1137/22m1504305},
  number = {6},
  journal = {SIAM Journal on Numerical Analysis},
  publisher = {Society for Industrial \& Applied Mathematics (SIAM)},
  author = {Bo\c{t},  Radu Ioan and Nguyen,  Dang-Khoa},
  year = {2023},
  month = {Nov},
  pages = {2813–2843}
}

@misc{yang2026stochastic,
      title={Stochastic Inertial {Krasnosel'skii-Mann} Iteration Achieves Near-Optimal Sample Complexity},
      author={Tong Yang and Tao Jiang and Yuejie Chi and Ashok Cutkosky and Lin Xiao},
      year={2026},
      eprint={2609.28543},
      archivePrefix={arXiv},
      primaryClass={stat.ML},
      url={https://arxiv.org/abs/2609.28543},
}

@misc{deepseekai2025deepseekv3technicalreport,
      title={DeepSeek-V3 Technical Report},
      author={DeepSeek-AI},
      year={2025},
      eprint={2412.19437},
      archivePrefix={arXiv},
      primaryClass={cs.CL},
      url={https://arxiv.org/abs/2412.19437},
}

@misc{lozhkov2024fineweb-edu,
    author       = { Lozhkov, Anton and Ben Allal, Loubna and von Werra, Leandro and Wolf, Thomas },
    title        = { FineWeb-Edu: the Finest Collection of Educational Content },
    year         = 2024,
    url          = { https://huggingface.co/datasets/HuggingFaceFW/fineweb-edu },
    doi          = { 10.57967/hf/2497 },
    publisher    = { Hugging Face }
}

@misc{jordan2024muon,
  author       = {Keller Jordan and Yuchen Jin and Vlado Boza and Jiacheng You and Franz Cesista and Laker Newhouse and Jeremy Bernstein},
  title        = {Muon: An optimizer for hidden layers in neural networks},
  year         = {2024},
  url          = {https://kellerjordan.github.io/posts/muon/}
}

@inproceedings{defazio2024road,
  title={The Road Less Scheduled},
  author={Defazio, Aaron and Yang, Xingyu and Mehta, Harsh and Mishchenko, Konstantin and Khaled, Ahmed and Cutkosky, Ashok},
  booktitle={Advances in Neural Information Processing Systems},
  volume={37},
  pages={9974--10007},
  year={2024},
  DOI={10.52202/079017-0320},
  url={https://doi.org/10.52202/079017-0320}
}

@article{Saad2025acceleration,
title={Acceleration methods for fixed-point iterations},
volume={34},
DOI={10.1017/S0962492924000096},
journal={Acta Numerica},
author={Saad, Yousef},
year={2025},
pages={805–890},
url={https://doi.org/10.1017/S0962492924000096}
}

@book{berinde2007iterative,
  author    = {Berinde, Vasile},
  title     = {Iterative Approximation of Fixed Points},
  series    = {Lecture Notes in Mathematics},
  volume    = {1912},
  publisher = {Springer},
  address   = {Berlin, Heidelberg},
  year      = {2007},
  edition   = {2nd},
  isbn      = {978-3-540-72234-2},
  URL       = {https://doi.org/10.1007/978-3-540-72234-2},
  DOI       = {10.1007/978-3-540-72234-2}
}

@ARTICLE{combettes2021strategies,
  author={Combettes, Patrick L. and Pesquet, Jean-Christophe},
  journal={IEEE Transactions on Signal Processing},
  title={Fixed Point Strategies in Data Science},
  year={2021},
  volume={69},
  pages={3878-3905},
  doi={10.1109/TSP.2021.3069677},
  url={https://doi.org/10.1109/TSP.2021.3069677}
}

@Incollection{Dong2021ConvThmRates,
author={Dong, Qiao-Li
and Ke, Shang-Hong
and Cho, Yeol Je
and Rassias, Themistocles M.},
editor={Cho, Yeol Je
and Jleli, Mohamed
and Mursaleen, Mohammad
and Samet, Bessem
and Vetro, Calogero},
title={Convergence Theorems and Convergence Rates for the General Inertial Krasnosel'ski{\v{\i}}--Mann Algorithm},
bookTitle={Advances in Metric Fixed Point Theory and Applications},
year={2021},
publisher={Springer Singapore},
address={Singapore},
pages={61--83},
isbn={978-981-33-6647-3},
doi={10.1007/978-981-33-6647-3_4},
url={https://doi.org/10.1007/978-981-33-6647-3_4}
}

@inproceedings{
yau2026emanesterov,
title={{EMA}-Nesterov: Stabilizing Nesterov's Lookahead for Accelerated Deep Learning Optimization},
author={Chung-Yiu Yau and Dawei Li and Athanasios Glentis and Valentyn Boreiko and Hoi To Wai and Mingyi Hong},
booktitle={The Fortieth Annual Conference on Neural Information Processing Systems},
year={2026},
url={https://openreview.net/forum?id=MTYA6Kc3Bb}
}

@ARTICLE{Tao2020primal,
  author={Tao, Wei and Pan, Zhisong and Wu, Gaowei and Tao, Qing},
  journal={IEEE Transactions on Cybernetics},
  title={Primal Averaging: A New Gradient Evaluation Step to Attain the Optimal Individual Convergence},
  year={2020},
  volume={50},
  number={2},
  pages={835-845},
  doi={10.1109/TCYB.2018.2874332}
}

@misc{defazio2022momentum,
      title={Momentum via Primal Averaging: Theoretical Insights and Learning Rate Schedules for Non-Convex Optimization}, 
      author={Aaron Defazio},
      year={2021},
      eprint={2010.00406},
      archivePrefix={arXiv},
      primaryClass={cs.LG},
      url={https://arxiv.org/abs/2010.00406}, 
}
